\documentclass[journal]{IEEEtran}
\usepackage{amsmath,amssymb,amsfonts}
\usepackage{algorithmic}
\usepackage{algorithm}
\usepackage{array}
\usepackage[caption=false,font=normalsize,labelfont=sf,textfont=sf]{subfig}
\usepackage{textcomp}
\usepackage{stfloats}
\usepackage{capt-of}
\usepackage{url}
\usepackage{verbatim}
\usepackage{graphicx}
\usepackage{cite}
\usepackage{booktabs}
\usepackage{tabularx}
\usepackage{multirow}
\usepackage{microtype}
\usepackage{xcolor}
\usepackage{placeins}
\usepackage{hyperref}
\hypersetup{hidelinks}
\renewcommand{\IEEEQED}{\IEEEQEDopen}

\newtheorem{theorem}{Theorem}
\newtheorem{proposition}{Proposition}
\newtheorem{lemma}{Lemma}

\newtheorem{definition}{Definition}

\usepackage[capitalize,nameinlink]{cleveref}
\crefname{figure}{Fig.}{Figs.}
\Crefname{figure}{Fig.}{Figs.}
\crefname{subfigure}{Fig.}{Figs.}
\Crefname{subfigure}{Fig.}{Figs.}
\crefname{table}{Table}{Tables}
\Crefname{table}{Table}{Tables}
\crefname{section}{Section}{Sections}
\Crefname{section}{Section}{Sections}
\crefname{subsection}{Section}{Sections}
\Crefname{subsection}{Section}{Sections}
\crefname{algorithm}{Algorithm}{Algorithms}
\Crefname{algorithm}{Algorithm}{Algorithms}
\crefname{equation}{}{}
\Crefname{equation}{}{}
\crefname{proposition}{Proposition}{Propositions}
\Crefname{proposition}{Proposition}{Propositions}
\crefname{lemma}{Lemma}{Lemmas}
\Crefname{lemma}{Lemma}{Lemmas}
\crefname{corollary}{Corollary}{Corollaries}
\Crefname{corollary}{Corollary}{Corollaries}
\crefname{definition}{Definition}{Definitions}
\Crefname{definition}{Definition}{Definitions}
\crefname{appendix}{Appendix}{Appendices}
\Crefname{appendix}{Appendix}{Appendices}

\newcommand{\DSGBC}{\textsc{DS-GBC}}
\newcommand{\DX}{d_{\mathrm{iso}}}
\newcommand{\Dset}{d_{\mathrm{set}}}

\newcolumntype{Y}{>{\raggedright\arraybackslash}X}

\begin{document}
\bstctlcite{IEEEexample:BSTcontrol}

\title{Beyond Isotropic Radii: Granular-Ball Clustering via Directional Quantile Support}

\author{Chuyi~Dai,
        Suping~Xu,
        Witold~Pedrycz,~\IEEEmembership{Life~Fellow,~IEEE,}
        Ding~Liu,
        Keyu~Liu,
        and~Hengrong~Ju%
\thanks{Chuyi Dai is with the Department of Electrical and Computer Engineering, University of Alberta, Edmonton, AB T6G 2R3, Canada (e-mail: cdai4@ualberta.ca).}%
\thanks{Suping Xu is with the School of Management, Nanjing University of Posts and Telecommunications, Nanjing 210003, China, also with the Department of Electrical and Computer Engineering, University of Alberta, Edmonton, AB T6G 2R3, Canada, and also with the State Key Laboratory of Novel Software Technology, Nanjing University, Nanjing 210023, China (e-mail: suping2@ualberta.ca).}%
\thanks{Witold Pedrycz is with the Department of Electrical and Computer Engineering, University of Alberta, Edmonton, AB T6G 2R3, Canada (e-mail: wpedrycz@ualberta.ca).}%
\thanks{Ding Liu is with the School of Mechano-Electronic Engineering, Xidian University, Xi'an 710071, China (e-mail: dliu@xidian.edu.cn).}%
\thanks{Keyu Liu is with the School of Computer, Jiangsu University of Science and Technology, Zhenjiang 212003, China (e-mail: kyliu@just.edu.cn).}%
\thanks{Hengrong Ju is with the School of Artificial Intelligence and Computer Science, Nantong University, Nantong 226019, China (e-mail: juhengrong@ntu.edu.cn).}}

\markboth{Dai \MakeLowercase{\textit{et al.}}: Beyond Isotropic Radii: Granular-Ball Clustering via Directional Quantile Support}%
{Dai \MakeLowercase{\textit{et al.}}: Beyond Isotropic Radii: Granular-Ball Clustering via Directional Quantile Support}

\maketitle

\begin{abstract}
Granular-ball clustering summarizes local samples into granular balls and forms clusters at this coarse granularity rather than over individual points. However, most methods measure inter-ball proximity through each ball's center and an isotropic radius set by the farthest member. This radius can grow with spread in other directions and with one outlying sample, so separate clusters may be falsely merged. To overcome this limitation, this article proposes directional-support granular-ball clustering (\DSGBC{}), based on a pair-facing quantile relation. \DSGBC{} projects the members of two balls onto the line joining their centers and measures the gap between facing boundaries placed at an upper quantile of the projections. The originality of this study lies in computing the relation between two balls from the distribution of each ball's members toward the other. Every ball thus has a separate boundary toward each neighbor, and this boundary is less sensitive to outlying samples than the radius. To preserve informative local distributions, \DSGBC{} builds the cover by energy-distance bisection, merges balls in nearest-neighbor rounds, and refines clusters using member distributions. We prove that the quantile boundary can reverse a cross-cluster link caused by an isolated member. With the balls fixed, it raises clustering accuracy (ACC) by 12.8 percentage points on ten held-out real-world datasets. Across 41 benchmarks, \DSGBC{} achieves the best mean rank among twelve methods in both ACC and the adjusted Rand index, and leads all granular-ball baselines on the held-out datasets without retuning.
\end{abstract}


\section{Introduction}
\label{sec:introduction}

\IEEEPARstart{C}{lustering} is a fundamental unsupervised learning task that partitions unlabeled data so that similar samples fall into the same group and dissimilar ones stay apart. Traditional methods such as $k$-means \cite{lloyd1982least} and DBSCAN \cite{ester1996dbscan} work directly on individual samples or their neighborhoods. Granular-ball clustering instead covers the data with a small number of granular balls (GBs) \cite{xia2019granular}, so later computations run on far fewer units. Each ball is a local group of samples, called its members, enclosed by a hypersphere. Its center is the mean of these members, and its radius is the distance from the center to the farthest one \cite{xia2022gbc,xia2024gbct}. Since a ball covers only part of a cluster, recovering the full cluster requires connecting the balls that belong to it. The final result therefore depends on how the balls are generated and how they are connected. Even when every ball is well formed, one link between balls from different clusters is enough to merge the two groups.

To decide which balls to connect, granular-ball clustering relies on a relation that measures how close each pair is. The GBC algorithm \cite{xia2022gbc}, for example, connects every pair of balls whose spheres overlap. However, when two clusters lie close together, balls from both sides can meet this condition and merge those groups into one. Instead of joining every such pair, GBCT \cite{xia2024gbct} measures the gap between the surfaces of two balls and links each ball to its closest neighbor. Both relations depend on a single radius for each ball.

\begin{figure}[!t]
  \centering
  \subfloat[]{\includegraphics[width=0.48\columnwidth]{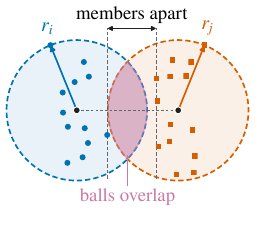}\label{fig:concept-iso}}
  \hfil
  \subfloat[]{\includegraphics[width=0.48\columnwidth]{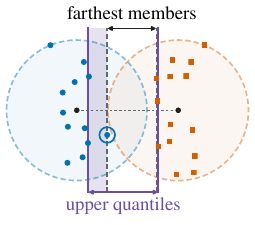}\label{fig:concept-pairfacing}}
  \caption{Comparing isotropic and pair-facing boundaries on the same pair of GBs. (a) The enclosing circles overlap, although the members remain apart. (b) Facing boundaries at the farthest member toward the other ball (dashed) and at an upper quantile (solid).}
  \label{fig:concept}
\end{figure}

The members of a ball are often spread unevenly, wide in one direction and narrow in another~\cite{XU2027115367}. However, the ball around them is isotropic, and its radius depends on the farthest member alone. Both properties can make balls from different clusters look close. When the members of two balls spread widely in other directions rather than toward each other, both radii grow and the spheres can overlap while the members stay apart, as shown in \cref{fig:concept-iso}. An ellipsoid can capture the main directions of spread \cite{guo2026granular}, but balls with the same ellipsoid can differ in how many members reach far toward a neighbor. Other methods compare a pair through shared samples or surrounding balls \cite{wang2026sagbc,xie2024adaptive,wang2026smgc}. All of these treat each ball as a whole, through a shape fixed before any neighbor is considered or through context around the pair. None of them uses the distribution of each ball's members toward the other. This paper takes a different perspective and compares two balls through the members that face each other.

One natural option is to place each ball's facing boundary at its farthest member toward the neighbor. Such a boundary ignores spread in other directions, but it still rests on a single sample, as the radius does. When this sample is noise, two balls can look close while most of their members stay apart, as shown in \cref{fig:concept-pairfacing}. This is the chaining effect known from single linkage \cite{hartigan1981consistency}. A facing boundary should instead reflect the members behind the farthest one.

Following these two ideas, we propose \textbf{D}irectional-\textbf{S}upport \textbf{G}ranular-\textbf{B}all \textbf{C}lustering (\DSGBC{}), which relies on member distributions rather than on a single sample. It first splits the data into compact balls by an energy cost over member distances, so that each ball keeps enough members. For every pair of balls, it places each facing boundary at an upper quantile of the members' reach toward the other ball. The gap between the two boundaries gives the \emph{pair-facing quantile relation}. The balls are then merged in rounds along the smallest gaps. Merging sees each pair only through its gap, so a final refinement uses the members themselves to fix small groups and split overly large ones. The main contributions of this paper are summarized as follows.

\begin{itemize}
  \item We propose the pair-facing relation to compare two balls through the distribution of each ball's members toward the other. On this relation we build \DSGBC{}, which also uses member distributions to split the data into balls and to refine the merged clusters.
  \item We prove that this relation captures member-distribution information beyond enclosing geometry. We also establish when it reverses a cross-cluster link caused by an isolated member, and when merging in rounds exactly recovers separated clusters.
  \item Across 41 datasets, \DSGBC{} achieves the best mean rank among all twelve methods in both clustering accuracy and the adjusted Rand index. On ten datasets held out from tuning, it leads all granular-ball baselines. Ablations show that the relation needs both the facing direction and the upper quantile, and that its gains are largest when the balls hold many members.
\end{itemize}

In the remainder of the paper, \cref{sec:related} reviews related work on granular-ball clustering and directional statistics, and \cref{sec:prelim} gives the formal definition of a granular ball and the two-stage problem setup. \Cref{sec:method} presents \DSGBC{} and analyzes its relation and merging rules. \Cref{sec:protocol} reports the experiments, and \cref{sec:conclusion} concludes the paper.

\section{Related Work}
\label{sec:related}

\subsection{Granular-Ball Clustering}

Granular computing groups related numeric data into coarser processing units referred to as information granules \cite{yao2005information}. Within this paradigm, granular-ball computing follows the finding that human perception attends to global structure first \cite{chen1982topological}. It starts from one ball that covers the data and splits the balls until each covers a compact local group. In clustering, early ball-based methods aimed primarily to accelerate existing algorithms. For example, Ball $k$-means represents each cluster with a ball to prune unnecessary point-to-centroid distance calculations in exact $k$-means \cite{xia2020fast}. Similarly, granular versions of density peaks clustering \cite{cheng2024gbdp} and DBSCAN \cite{cheng2024gbdbscan} operate on balls to reduce cost on large data, and GBSC runs spectral clustering on a graph whose nodes are the balls \cite{xie2023efficient}. In these methods, the clustering rule follows a classical paradigm while balls serve primarily to accelerate computation.

Instead of adapting a classical algorithm, other methods build clusters directly from the relation between balls \cite{xia2022gbc,xia2024gbct,jin2026gbhc,zhang2026agbmcc}. These methods first score how close each pair of balls is and then group them using different merging rules. One common choice is a threshold-based rule, which joins every pair that meets a distance condition. For example, the GBC algorithm joins all overlapping balls \cite{xia2022gbc,xia2024gbct}, while GBHC and AGB-MCC merge balls once they intersect \cite{jin2026gbhc,zhang2026agbmcc}. Single linkage instead merges only the closest remaining pair one at a time \cite{murtagh2012algorithms}. By contrast, round-based rules let each ball or group choose its nearest neighbor and join all chosen pairs at once. Bor\r{u}vka's algorithm \cite{nesetril2001boruvka}, first-neighbor clustering \cite{sarfraz2019finch}, and GBCT \cite{xia2024gbct} follow this strategy. Because these merging rules use the same pairwise scores in different ways, changing the relation can affect each method differently.

Before any merging takes place, ball generation constructs the cover of local groups passed to downstream clustering. The original GBC algorithm splits balls by a quality measure based on the average radius \cite{xia2022gbc,xia2024gbct}. To improve ball quality, GB-POJG combines coverage and specificity to select the balls with the highest overall quality \cite{jia2025gbpojg}. RGGB further uses the principle of justifiable granularity to adjust ball granularity through iterative regeneration \cite{li2025rggb}. Similarly, MDL-GBG compares the description lengths of local models to keep, split, or remove a ball \cite{xian2026mdlgbg}. Once these covers are formed, GB-POJG passes them to granular density peaks or spectral clustering, while MDL-GBG uses agglomerative clustering. Better covers supply purer local groups to the clustering step that follows, while the linking steps continue to compare balls primarily through their centers and enclosing radii.

\subsection{Geometry and Member Information}

Several methods go beyond a fixed enclosing radius by enriching each ball's geometry or metric. Keeping spherical balls, GBHC adjusts each radius iteratively using neighboring center distances \cite{jin2026gbhc}, while AGB-MCC filters out loose balls before linking compact ones \cite{zhang2026agbmcc}. To capture directional spread, GE-DPC replaces each ball with an ellipsoid and compares centers by a shape-dependent distance \cite{guo2026granular}. W-GBC instead learns adaptive feature weights during ball splitting and measures distances in the weighted space \cite{xie2024wgbc}. In each case, a ball's size, shape, or feature weighting is fixed before any specific neighbor is considered.

A second group keeps simple balls and brings in shared samples or surrounding balls. For example, SAGBC connects pairs by spatial proximity and soft member overlap \cite{wang2026sagbc}, while NGBC fuses natural GBs that share samples \cite{xie2024adaptive}. Relying instead on surrounding balls, LGBQPC compares them along geodesic paths of a nearest-neighbor ball graph \cite{jia2025lgbqpc}. SMGC ranks fusion candidates by how many ball centers fall in a region between the pair \cite{wang2026smgc}. Combining internal and neighborhood information, GBK-DPC estimates each ball's local density from its median member-to-center distance and a density over neighboring centers \cite{ni2026gbkdpc}. Although this median is less sensitive to isolated samples, it treats every direction equally. Local granular-ball density has also been explored for outlier detection by constructing neighborhoods through fuzzy relations between balls \cite{su2025gbdo}. Thus, member and structural information enter mainly through shared samples, surrounding balls, or direction-free summaries.

Defining relations between local units is also central beyond granular-ball clustering. For example, natural density peaks have been used as representatives, with graph distances between them capturing nonconvex cluster structures \cite{cheng2024ndp}. Similarly, PeakPad forms complex clusters by joining such peaks according to a minimum padding cost \cite{guan2026peakpad}. Rather than relying on density peaks or padding costs, \DSGBC{} computes its pair-facing gap directly from the member projections of two balls.

\subsection{Directional Statistics and Boundary Shrinkage}

To describe how a point set extends in a given direction, convex geometry and directional statistics examine its one-dimensional projections. The maximum projection defines the support function of the convex hull \cite{schneider2013convex}. Because a single point can set that extreme value, a projection quantile instead moves the boundary inward. Kong and Mizera study these quantile boundaries across directions for a single point set \cite{kong2012quantile}. In clustering, moving boundaries inward before comparing groups has also been used to resist chaining. CURE represents each cluster by several well-scattered points, shrinks them toward the centroid by a fixed fraction, and merges clusters with the nearest representatives \cite{guha1998cure}. That shrinkage fraction stays the same for every cluster and neighbor. CHAMELEON instead makes comparison depend on the specific pair through the interface between two subclusters on a sample-level nearest-neighbor graph \cite{karypis1999chameleon}.

\DSGBC{} uses the projection quantile to relate two balls. The direction comes from the pair, and each boundary moves inward according to the members of its ball rather than by a fixed fraction. The resulting relation needs only the two balls and can therefore be used with any cover and any granular-ball merging strategy.

\section{Preliminaries}
\label{sec:prelim}
\label{sec:gb}
\label{sec:problem}

\begin{figure}[!t]
  \centering
  \subfloat[]{\includegraphics[width=0.32\columnwidth]{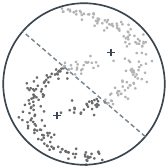}\label{fig:gb-stage-root}}
  \hfil
  \subfloat[]{\includegraphics[width=0.32\columnwidth]{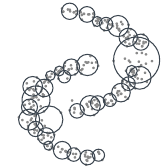}\label{fig:gb-stage-cover}}
  \hfil
  \subfloat[]{\includegraphics[width=0.32\columnwidth]{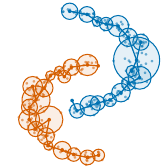}\label{fig:gb-stage-merge}}
  \caption{Granular-ball clustering on two moons. (a) The dataset as one ball and its first 2-means split. (b) The cover of $M$ balls. (c) $K=2$ clusters formed by joining balls along the smallest-weight links.}
  \label{fig:gb-stages}
\end{figure}

Let $X=(x_n)_{n=1}^N$ be a dataset of $N$ samples in $\mathbb R^d$, and let $K$ be the number of clusters. Each feature is min-max normalized to $[0,1]$, so all distances below are computed on the normalized samples. Granular-ball clustering works in two stages \cite{xia2019granular,xia2024gbct}. It first represents the dataset by a small number of local hyperspheres, called granular balls, and then groups these balls into $K$ clusters, as shown in \cref{fig:gb-stages}. Most methods build these balls from the top down \cite{xia2022gbc,xia2024gbct,cheng2024gbdp}. The whole dataset starts as one ball and is split repeatedly by 2-means until every part meets an average-radius or size criterion. Sparse samples are often set aside until final labeling.

The retained samples fall into $M\ll N$ balls, which form the cover of the dataset, as shown in \cref{fig:gb-stage-cover}. Each ball is formally defined as follows.

\begin{definition}[Granular ball]
\label{def:gb}
A granular ball (GB) $A_i=(x_n)_{n\in I_i}$ is a group of $n_i=|I_i|$ samples of $X$, called its members, where $I_i\subseteq\{1,\ldots,N\}$ holds their indices \cite{xia2022gbc,xia2024gbct}. Its center and radius are
\begin{equation}
 c_i=\frac{1}{n_i}\sum_{n\in I_i}x_n,
 \qquad r_i=\max_{n\in I_i}\lVert x_n-c_i\rVert_2,
\label{eq:gb-def}
\end{equation}
where $c_i$ is the mean of the members and $r_i$ is the distance from $c_i$ to the farthest member, so the hypersphere $\{x\in\mathbb R^d:\lVert x-c_i\rVert_2\leq r_i\}$ contains all of them.
\end{definition}

The empirical distribution of $A_i$ is the member distribution of the GB. Each retained sample belongs to exactly one GB of the cover, so $I_i\cap I_j=\emptyset$ for $i\neq j$, whereas the hyperspheres of two GBs may overlap.

A cluster usually spans many balls, so the second stage must decide which of them to connect. This decision has two parts. A relation gives each pair of balls a link weight $W_{ij}\geq0$, where a smaller weight means a stronger link. A merging procedure, called a merger, then joins the balls into $K$ clusters along the smallest-weight links, as shown in \cref{fig:gb-stage-merge}. The merger uses only these weights, so the relation alone decides which balls are joined first. A good relation therefore makes links within a cluster lighter than links between clusters.

Prior granular-ball methods compute these summaries once for each ball and link the balls through them \cite{xia2022gbc,xia2024gbct}. Each sphere reaches the same distance $r_i$ in every direction, so its boundary toward a neighbor does not depend on where that neighbor lies. For two balls with center distance $d_{ij}=\lVert c_i-c_j\rVert_2$, the resulting isotropic gap $\DX(A_i,A_j)=d_{ij}-r_i-r_j$ is the signed distance between their sphere surfaces. The GBC algorithm joins every pair with $\DX\leq0$ \cite{xia2022gbc}, and GBCT links each ball to its nearest neighbor under $\DX$ \cite{xia2024gbct}. In both algorithms, the member distribution of a ball enters a link only through its center and radius.

As a boundary toward a neighbor, the radius has two weaknesses. When the members spread perpendicular to the line between the two centers, both radii grow and $\DX$ drops, even though the two member sets stay apart, as shown in \cref{fig:concept-iso}. The radius is also set by the single farthest member, so one isolated sample can push the whole boundary outward.

\section{Directional-Support Granular-Ball Clustering}
\label{sec:method}

\begin{figure*}[!t]
  \centering
  \includegraphics[width=0.86\textwidth]{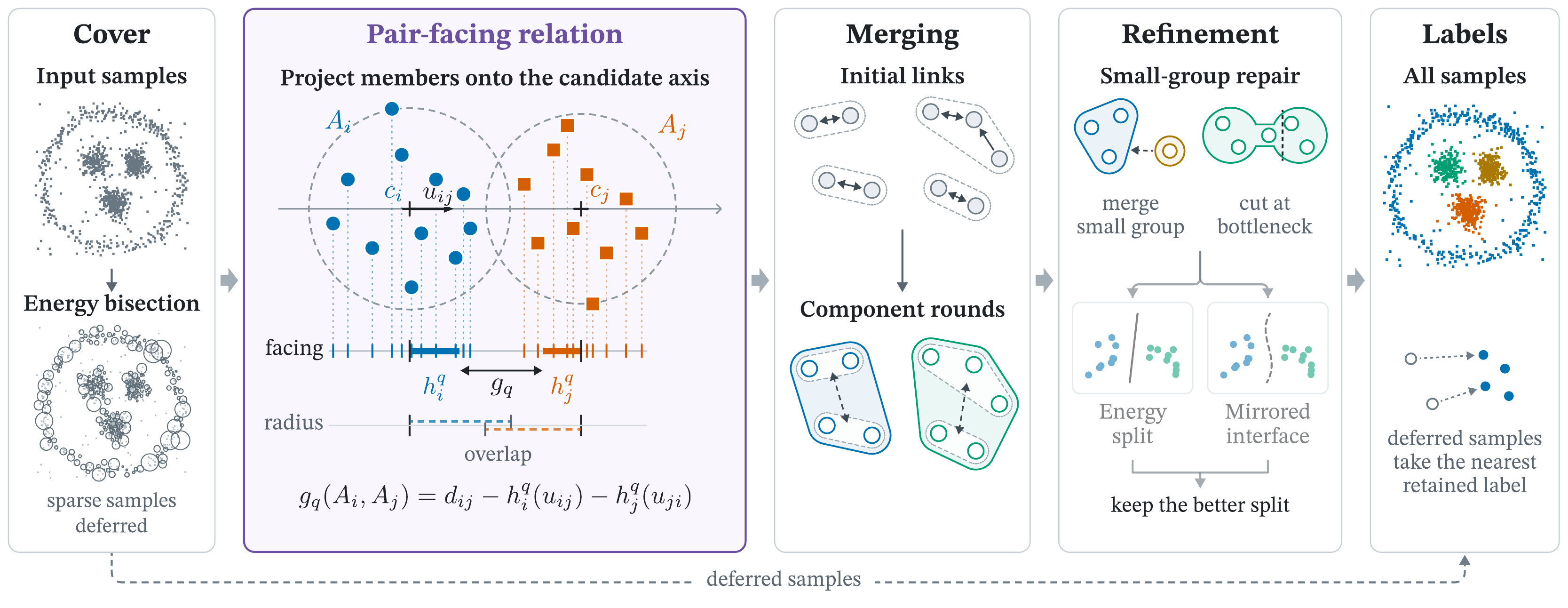}
  \caption{Overview of \DSGBC{}. Energy bisection splits the normalized samples into GBs and sets aside sparse samples. For each pair of GBs, the members are projected onto the line between the two centers, and an upper quantile on each side sets a facing boundary. The gap between the two boundaries determines the link weight. The GBs merge in nearest-neighbor rounds into $K$ groups, and refinement fixes small and overly large groups. Retained samples take the labels of their groups, and each set-aside sample takes the label of its nearest retained sample.}
  \label{fig:method-overview}
\end{figure*}

In \DSGBC{}, the relation between two GBs depends on how their members are distributed toward each other, rather than on their centers and radii. We first build a cover by energy bisection, as shown in \cref{fig:method-overview}. For each pair of GBs, we then set their facing boundaries from an upper quantile of their member projections along the line joining their centers, and the gap between these boundaries guides batch merging and refinement.

\subsection{Energy-Based Cover Construction}
\label{sec:cover}

The pair-facing relation compares two GBs through their member distributions, so the cover must preserve local distributions accurately. We build the cover from the top down and split each GB into two children. In 2-means, by contrast, each sample joins its nearest centroid, so a dispersed group can lose its outer samples to a compact neighbor. To account for the full member distribution, we compare candidate children by the energy distance \cite{szekely2013energy,franca2021kernel}. Starting from the two farthest members of a GB, each member $x$ joins over repeated rounds the child $C$ with the smaller energy cost
\begin{equation}
 e(x,C)=\frac{1}{|C|}\sum_{y\in C}\lVert x-y\rVert_2
 -\frac{1}{2|C|^2}\sum_{y,z\in C}\lVert y-z\rVert_2,
\label{eq:energy-cost}
\end{equation}
where $y$ and $z$ range over the members of $C$. The first term measures the average distance from $x$ to these members, and the second accounts for their internal dispersion, allowing a dispersed child to keep its outer samples. Together, the two terms equal half the energy distance between $x$ and the member distribution of $C$ \cite{sejdinovic2013equivalence}.

Each GB should hold enough members to represent its local region while staying compact enough to avoid linking separate clusters. We therefore split a small GB only when its two candidate halves are clearly separated. If an isolated member shifts a GB's center and enlarges its radius, we reassign it to the GB of its nearest non-outlier sample. We then further split any GB whose radius still exceeds $R$ times the median radius. Finally, we set aside single-member GBs and sparse GBs until final labeling, since links through them can bridge separate clusters. Unlike GBDO \cite{su2025gbdo}, which uses fuzzy ball neighborhoods to score anomalies, our handling only prevents isolated samples from distorting inter-ball links. The exact criteria and thresholds are given in \cref{app:runtime}.

\subsection{Pair-Facing Quantile Relation}
\label{sec:gap}

Once the cover is built, we measure the proximity between two GBs along the line joining their centers. Projecting the members onto this line measures how far each GB extends toward the other, independently of its perpendicular spread. Placing each facing boundary at the farthest projection is a natural choice, yet a single isolated member can dominate that extreme value and make two separate GBs appear close. We instead place each facing boundary at an upper quantile of the projections, so that it reflects the projected member distribution rather than a single extreme sample. The gap between the two boundaries then determines the link weight.

Formally, consider two GBs $A_i$ and $A_j$ with distinct centers $c_i$ and $c_j$ at distance $d_{ij}=\lVert c_i-c_j\rVert_2$. The line through $c_i$ and $c_j$ defines their candidate axis, with unit directions
\begin{equation}
 u_{ij}=\frac{c_j-c_i}{d_{ij}},\qquad u_{ji}=-u_{ij}.
\label{eq:axis-direction}
\end{equation}
Projecting each member $x_n$ of $A_i$ onto this axis gives the coordinate $u_{ij}^{\top}(x_n-c_i)$, measuring how far $x_n$ reaches from $c_i$ toward $A_j$. In the same way, the members of $A_j$ are projected from $c_j$ along $u_{ji}$, as shown in the pair-facing panel of \cref{fig:method-overview}.

\begin{definition}[Pair-facing gap]
\label{def:gap}
For two GBs $A_i$ and $A_j$ with distinct centers and a quantile level $q\in(0,1]$, the facing extent of $A_i$ toward $A_j$ is the $q$-quantile of its $n_i$ member projections,
\begin{equation}
 h_i^q(u_{ij})=Q_q\bigl((u_{ij}^{\top}(x_n-c_i))_{n\in I_i}\bigr),
\end{equation}
where $Q_q$ is the linear sample quantile defined in \cref{app:runtime}. The pair-facing gap between $A_i$ and $A_j$ is
\begin{equation}
 g_q(A_i,A_j)=d_{ij}-h_i^q(u_{ij})-h_j^q(u_{ji}),
\label{eq:gap}
\end{equation}
where $h_i^q(u_{ij})$ and $h_j^q(u_{ji})$ mark the facing boundaries of $A_i$ and $A_j$ on the candidate axis, so $g_q$ is the signed distance between them, positive when they are apart, zero when they coincide, and negative when they cross.
\end{definition}

The quantile level $q$ controls how far each facing boundary reaches toward the neighbor, and every pair defines its own axis. The default quantile level is $q=0.85$, selected on the development datasets and kept fixed across all benchmarks. Since the merger depends only on the order of the link weights, we turn these pairwise gaps into non-negative link weights $W_q$ by one common shift, as detailed in \cref{app:runtime}.

At $q=1$, the boundary is set by the largest projection, and $g_q$ becomes the maximum-support gap $g_1$. This projection is the support function of the centered members' convex hull in direction $u_{ij}$ \cite{schneider2013convex}, so $g_1$ depends on each GB only through its center and convex hull. Moving from the isotropic gap $\DX$ to $g_1$ and then to $g_q$ addresses the two weaknesses of the radius one step at a time. Measured along $u_{ij}$, $g_1$ removes the perpendicular spread that enlarges the radius, while $g_q$ also considers the projected members behind the maximum and is less sensitive to a single farthest sample.

Lowering $q$ below $1$ shifts each boundary inward from the largest projection. Let $s_i^q=h_i^1(u_{ij})-h_i^q(u_{ij})$ be this inward movement for $A_i$, with $s_j^q$ defined in the same way along $u_{ji}$. By \cref{eq:gap}, the inward movements of both GBs enlarge $g_1$ into $g_q$,
\begin{equation}
 g_q(A_i,A_j)=g_1(A_i,A_j)+s_i^q+s_j^q.
\label{eq:gap-split}
\end{equation}
When $q\in(0,1)$ and $A_i$ has few members, the $q$-quantile falls between its two largest projections, and $s_i^q$ is proportional to their spacing $\Delta_i$,
\begin{equation}
 s_i^q=(1-q)(n_i-1)\Delta_i\quad\text{for}\quad 2\leq n_i\leq\frac{2-q}{1-q}.
\label{eq:closed-form}
\end{equation}
The boundary therefore moves inward by an amount that adapts to $\Delta_i$, rather than by a fixed fraction of its extent as in CURE's shrinkage \cite{guha1998cure}. This inward shift is large when the largest projection is isolated from the rest and nearly zero when the two largest projections are closely spaced.

This dependence on the projected member distribution gives $g_q$ two properties, both proved in \cref{app:proofs}. First, $g_q$ captures member information beyond enclosing geometry. Even when every GB keeps the same center, radius, covariance matrix, and convex hull, changing how the interior members are arranged can change which neighbor $g_q$ prefers. Neither $g_1$ nor fixed shrinkage can tell these arrangements apart. Second, $g_q$ can correct a wrong neighbor choice of $g_1$. When an isolated member makes a cross-cluster link look shorter than a within-cluster link under $g_1$, pulling the boundary back from that isolated member enlarges the cross-cluster gap much more than the within-cluster gap. Once this extra growth exceeds the initial lead of the cross-cluster link, $g_q$ reverses the choice to the within-cluster neighbor.

\subsection{Batch Merging}
\label{sec:merge}

Once the link weights $W_q$ are computed, we group the GBs into $K$ clusters through standard rounds of nearest-neighbor merging \cite{nesetril2001boruvka,xia2024gbct}. In the initial round, each GB links to its nearest neighbor under $W_q$ to form connected components. In each subsequent round, the distance between two components, called their group weight, is the smallest entry of $W_q$ between their GBs. Every component then links to its nearest component, and connected components merge. Merging all pairs at once can merge past the target cluster count $K$, so the merger $\mathsf B$ limits the merges in each round and switches to pairwise merging if a round drops below $K$, ensuring that the procedure stops at $K$ groups, as detailed in \cref{alg:batch} of \cref{app:runtime}.

Consider a target partition $\mathcal T$ of the $M$ GBs into $K$ clusters, each containing at least two GBs. Symmetric, non-negative weights $W$ strictly separate $\mathcal T$ when every link between different targets is heavier than the minimum-spanning-tree edges needed to connect each target internally. Under strict separation, every GB links to a neighbor inside its own target in the initial round, so the initial components never mix different targets. A cross-target merge can occur only if some target already forms a single initial component and must link outward in the next round.

\begin{theorem}[Exact recovery by batch merging]
\label{thm:batch}
Let $W$ be symmetric and non-negative, let $2\leq K<M$, and let every target of $\mathcal T$ contain at least two GBs. If $W$ strictly separates $\mathcal T$, then $\mathsf B(W,K)=\mathcal T$ if and only if one of the following conditions holds.
\begin{enumerate}
  \item The initial components already form $K$ groups.
  \item The first component round drops below $K$ groups and switches to pairwise merging.
  \item Every target contains at least two initial components.
\end{enumerate}
\end{theorem}

The proof is given in \cref{app:proofs}.

\subsection{Coarse-to-Fine Cluster Refinement}
\label{sec:labels}

Batch merging forms the core partition on the GB graph using one weight per pair. However, a small isolated group may take up one of the $K$ clusters, forcing two touching clusters to share an overly large group. We refine the core partition at two levels of granularity, first on the GB graph and then through the member distributions. Each step pairs a merge with a split to keep the number of groups fixed. In the first step, each small group merges into its nearest neighboring group, and the group whose minimum spanning tree has the largest-weight edge is cut at that bottleneck edge, removing its weakest internal link.

When two touching clusters inside an overly large group leave no such weak link on the GB graph, the second step turns to the members. We merge a remaining small fragment into a neighboring group and split the GBs of the overly large group into two subgroups by comparing their member distributions in two ways. The energy split divides the group's GBs using the energy cost \cref{eq:energy-cost} over all members in the group. The mirrored-interface split instead compares the local member distributions on the two sides of each candidate cut. Because both splits operate at the GB level, we directly keep the partition with the larger minimum group weight under $W_q$, as detailed in \cref{app:runtime}. Finally, each retained sample takes the label of its group, and each set-aside sample takes the label of its nearest retained sample. \Cref{alg:core} summarizes the procedure.

\begin{algorithm}[!t]
\caption{\DSGBC{}}
\label{alg:core}
\begin{algorithmic}[1]
\REQUIRE Samples $X$, cluster count $K$, quantile level $q$, radius multiplier $R$.
\STATE Build the cover $A_1,\ldots,A_M$ from the normalized samples by energy bisection with radius multiplier $R$; set aside sparse GBs and single-member GBs.
\IF{$M<K$ or two GB centers coincide}
  \RETURN invalid cover.
\ENDIF
\STATE For every pair $i<j$, project $A_i,A_j$ along $u_{ij}$ to compute $g_q(A_i,A_j)$ by \cref{eq:gap}, and shift the gaps to form $W_q$.
\STATE $\Pi_{\mathrm B}\leftarrow\mathsf B(W_q,K)$ (the core partition).
\STATE $\Pi^{\star}\leftarrow\mathrm{Refine}(\Pi_{\mathrm B},W_q,\{A_i\}_{i=1}^M)$, keeping $K$ groups.
\STATE Label each retained sample by its group in $\Pi^{\star}$ and each set-aside sample by its nearest retained sample.
\RETURN the sample labels.
\end{algorithmic}
\end{algorithm}

\subsection{Computational Complexity}
\label{sec:complexity}

Energy bisection builds the cover in $O(N^2d)$ time when splits are balanced and assignment rounds are bounded, as each split under \cref{eq:energy-cost} computes pairwise distances among its members. Given a cover of $M\ll N$ retained GBs, forming the relation matrix $W_q$ is much faster. Because each retained sample is projected toward the remaining $M-1$ GBs, computing $W_q$ takes $O(MNd)$ time and $O(M^2)$ memory, well below the $O(N^2d)$ cost of comparing all sample pairs directly. Operating solely on $W_q$, batch merging runs in $O(M^2\log M)$ time when each round halves the number of components and in $O(M^3)$ time in the worst case. Overall, cover construction and sample-level energy evaluations account for the main $O(N^2d)$ cost of \DSGBC{}, whereas the pair-facing relation itself adds only $O(MNd)$ time and $O(M^2)$ space on any cover.

\section{Experiments}
\label{sec:protocol}

In this section, we first compare \DSGBC{} with existing clustering methods on synthetic and real-world datasets. We then fix the cover and the merger and replace only the relation to evaluate the pair-facing gap on its own. Finally, we test how the cover, the merger, the number of members per GB, and the parameters affect the results.

\subsection{Experimental Setup}
\label{sec:exp-setup}

\begin{table}[!t]
\caption{The 41 benchmark datasets.}
\label{tab:dataset-summary}
\centering\scriptsize
\setlength{\tabcolsep}{2.4pt}
\renewcommand{\arraystretch}{0.84}
\begin{tabular}{@{}lrrr@{\hspace{8pt}}lrrr@{}}
\toprule
Dataset & $N$ & $d$ & $K$ & Dataset & $N$ & $d$ & $K$ \\
\midrule
\multicolumn{8}{@{}l}{\emph{Synthetic benchmarks}$^{\mathrm{a}}$} \\
A\_y & 1735 & 2 & 6 & N\_y & 1016 & 2 & 4 \\
B\_y & 7679 & 2 & 7 & O\_y & 6698 & 2 & 5 \\
C\_y & 7200 & 2 & 6 & P\_y & 5000 & 2 & 5 \\
D\_y & 6800 & 2 & 9 & noise1 & 2082 & 2 & 6 \\
E\_y & 1438 & 2 & 3 & noise2 & 9214 & 2 & 7 \\
F\_y & 1641 & 2 & 3 & noise3 & 1716 & 2 & 2 \\
G\_y & 1039 & 2 & 4 & noise4 & 3880 & 2 & 3 \\
H\_y & 212 & 2 & 3 & noise5 & 1094 & 2 & 4 \\
I\_y & 1043 & 2 & 2 & noise6 & 7650 & 2 & 9 \\
J\_y & 1020 & 2 & 3 & overlap1 & 788 & 2 & 7 \\
K\_y & 1502 & 2 & 2 & overlap2 & 1280 & 2 & 3 \\
L\_y & 3603 & 2 & 3 & overlap3 & 1500 & 2 & 3 \\
M\_y & 1427 & 2 & 4 & overlap4 & 1400 & 2 & 2 \\
\midrule
\multicolumn{8}{@{}l}{\emph{Real-world benchmarks}$^{\mathrm{b,c}}$} \\
Ecoli & 336 & 7 & 8 & WDBC & 569 & 30 & 2 \\
Isolet & 7797 & 617 & 26 & Digits & 1797 & 64 & 10 \\
Sonar & 208 & 60 & 2 & Vehicle & 846 & 18 & 4 \\
HAR Smartphones & 10299 & 561 & 6 & Yeast & 1484 & 8 & 10 \\
Wireless Indoor & 2000 & 7 & 4 & Segment & 2310 & 19 & 7 \\
Cell$^{\mathrm{d}}$ & 8681 & 2 & 20 & Waveform & 5000 & 40 & 3 \\
Soybean & 683 & 35 & 19 & Optdigits & 5620 & 64 & 10 \\
Wine & 178 & 13 & 3 &  & & &  \\
\bottomrule
\end{tabular}

\vspace{2pt}
\begin{minipage}{\columnwidth}
\scriptsize\raggedright
$^{\mathrm{a}}$From the public GBCT benchmarks \cite{xia2024gbct}.\quad $^{\mathrm{b}}$UCI Machine Learning Repository.\\
$^{\mathrm{c}}$OpenML and scikit-learn.\quad $^{\mathrm{d}}$Public NGBC repository \cite{xie2024adaptive}.
\end{minipage}
\end{table}

We evaluate the methods on 41 benchmarks comprising 26 two-dimensional synthetic datasets and 15 real-world datasets, whose sizes, dimensions, class counts, and sources are summarized in \cref{tab:dataset-summary}. Every method receives the same features, min-max normalized to $[0,1]$, and NGBC further standardizes them in its official code. To select default parameters without tuning on the test benchmarks, we combine the 26 synthetic datasets with five UCI datasets (Ecoli, Isolet, Sonar, HAR Smartphones, and Wireless Indoor) to form a 31-dataset development set, while holding out the remaining ten real-world datasets for evaluation without tuning again. Selected by mean adjusted Rand index (ARI) on the 31 development datasets, \DSGBC{} uses $q=0.85$, $R=8$, and three cover and refinement thresholds across all 41 benchmarks. We score partitions by accuracy (ACC) under Hungarian matching, ARI, normalized mutual information (NMI), and macro-F1, excluding ground-truth noise samples.

We compare \DSGBC{} with eight granular-ball clustering methods, namely GBCT \cite{xia2024gbct}, AGB-MCC \cite{zhang2026agbmcc}, GBSC \cite{xie2023efficient}, MDL-GBG \cite{xian2026mdlgbg}, W-GBC \cite{xie2024wgbc}, GE-DPC \cite{guo2026granular}, NGBC \cite{xie2024adaptive}, and SAGBC \cite{wang2026sagbc}, as well as three classical clustering algorithms, namely HCDC \cite{yang2023hcdc}, $k$-means \cite{lloyd1982least}, and DBSCAN-$K$, which tunes the neighborhood radius of DBSCAN \cite{ester1996dbscan} to return a partition closest to $K$ clusters. NGBC and SAGBC infer the cluster count on their own, and every other method receives the ground-truth class count as $K$. The tunable parameters of these comparison methods are also selected by mean ARI on the 31 development datasets. All methods keep their fixed settings on the ten held-out real-world datasets. Dataset links, parameter grids, and full metric tables are provided in \cref{app:supporting-results,app:extended-results}.

\subsection{Clustering Accuracy and Efficiency}
\label{sec:exp-comparison}

\begin{table*}[!t]
\caption{ACC on the 31 development datasets.}
\label{tab:main-all}
\centering\scriptsize
\setlength{\tabcolsep}{1.5pt}
\renewcommand{\arraystretch}{0.84}
\begin{tabular}{@{}lcccccccccccc@{}}
\toprule
Dataset & DS-GBC & GBCT & AGB-MCC & GBSC & MDL-GBG & W-GBC & GE-DPC & HCDC & \(k\)-means & DBSCAN-\(K\) & NGBC & SAGBC \\
 & \textit{(ours)} & \cite{xia2024gbct} & \cite{zhang2026agbmcc} & \cite{xie2023efficient} & \cite{xian2026mdlgbg} & \cite{xie2024wgbc} & \cite{guo2026granular} & \cite{yang2023hcdc} & \cite{lloyd1982least} & \cite{ester1996dbscan} & \cite{xie2024adaptive} & \cite{wang2026sagbc} \\
\midrule
A\_y & \textbf{1.000} & \textbf{1.000} & \textbf{1.000} & 0.625 & 0.453 & 0.510 & 0.449 & \textbf{1.000} & 0.487 & \textbf{1.000} & \textbf{1.000} & \underline{0.663} \\
B\_y & \textbf{1.000} & \textbf{1.000} & 0.675 & \underline{0.691} & 0.680 & 0.520 & 0.676 & \textbf{1.000} & 0.595 & 0.336 & \textbf{1.000} & 0.568 \\
C\_y & \textbf{0.997} & 0.770 & 0.945 & 0.735 & 0.651 & 0.528 & 0.662 & 0.341 & 0.620 & 0.550 & \underline{0.995} & 0.714 \\
D\_y & \textbf{0.999} & 0.909 & \textbf{0.999} & 0.629 & 0.429 & 0.495 & 0.470 & 0.759 & 0.456 & \underline{0.990} & 0.976 & 0.711 \\
E\_y & \textbf{1.000} & \textbf{1.000} & 0.907 & \textbf{1.000} & \underline{0.999} & 0.825 & 0.499 & \textbf{1.000} & 0.806 & \textbf{1.000} & 0.512 & 0.919 \\
F\_y & \textbf{0.998} & \textbf{0.998} & 0.878 & 0.995 & 0.920 & 0.955 & 0.745 & 0.863 & 0.979 & 0.874 & \underline{0.997} & 0.896 \\
G\_y & \underline{0.997} & \underline{0.997} & 0.996 & \textbf{1.000} & 0.996 & 0.770 & 0.905 & \underline{0.997} & 0.996 & 0.976 & 0.996 & 0.977 \\
H\_y & \textbf{1.000} & \textbf{1.000} & \textbf{1.000} & \textbf{1.000} & \underline{0.995} & 0.892 & 0.896 & \textbf{1.000} & 0.958 & 0.825 & \textbf{1.000} & 0.335 \\
I\_y & \textbf{1.000} & \textbf{1.000} & \underline{0.999} & \underline{0.999} & 0.996 & 0.996 & 0.996 & 0.997 & 0.995 & 0.988 & \textbf{1.000} & 0.975 \\
J\_y & \textbf{1.000} & \underline{0.999} & 0.994 & \textbf{1.000} & 0.533 & 0.670 & 0.664 & \textbf{1.000} & 0.683 & 0.986 & 0.866 & 0.744 \\
K\_y & \textbf{1.000} & \textbf{1.000} & \textbf{1.000} & \textbf{1.000} & 0.815 & 0.828 & 0.551 & \textbf{1.000} & 0.832 & \underline{0.997} & \textbf{1.000} & 0.856 \\
L\_y & \textbf{1.000} & \textbf{1.000} & \textbf{1.000} & \textbf{1.000} & 0.380 & 0.362 & 0.435 & \textbf{1.000} & 0.335 & \textbf{1.000} & \textbf{1.000} & \underline{0.560} \\
M\_y & \textbf{0.994} & 0.552 & \textbf{0.994} & 0.990 & 0.374 & 0.432 & 0.512 & \underline{0.993} & 0.400 & 0.958 & \textbf{0.994} & 0.502 \\
N\_y & \textbf{1.000} & \textbf{1.000} & 0.747 & \textbf{1.000} & 0.707 & 0.688 & 0.644 & \textbf{1.000} & 0.675 & \underline{0.999} & \textbf{1.000} & 0.725 \\
O\_y & \textbf{1.000} & \textbf{1.000} & 0.881 & \textbf{1.000} & \underline{0.998} & 0.762 & 0.828 & \textbf{1.000} & \textbf{1.000} & 0.983 & \textbf{1.000} & 0.910 \\
P\_y & \textbf{0.774} & 0.414 & 0.410 & 0.748 & 0.701 & \underline{0.766} & 0.746 & 0.415 & 0.657 & 0.461 & 0.400 & 0.411 \\
noise1 & \textbf{1.000} & \textbf{1.000} & 0.941 & 0.561 & 0.422 & 0.466 & 0.654 & 0.642 & 0.488 & \underline{0.999} & 0.524 & 0.780 \\
noise2 & 0.738 & \textbf{0.817} & 0.764 & 0.645 & 0.678 & 0.249 & 0.647 & 0.665 & 0.593 & \underline{0.814} & 0.367 & 0.654 \\
noise3 & \textbf{1.000} & \textbf{1.000} & \textbf{1.000} & \underline{0.986} & 0.789 & 0.824 & 0.916 & 0.666 & 0.832 & 0.666 & 0.666 & 0.951 \\
noise4 & \textbf{1.000} & \textbf{1.000} & \textbf{1.000} & 0.367 & 0.352 & 0.361 & 0.453 & \textbf{1.000} & 0.335 & \textbf{1.000} & \underline{0.833} & 0.569 \\
noise5 & \textbf{1.000} & \textbf{1.000} & 0.772 & 0.667 & 0.326 & 0.642 & 0.726 & \textbf{1.000} & 0.671 & \underline{0.904} & 0.621 & 0.621 \\
noise6 & 0.892 & \textbf{0.998} & 0.724 & 0.529 & 0.517 & 0.432 & 0.610 & \underline{0.932} & 0.459 & 0.755 & 0.341 & 0.519 \\
overlap1 & \textbf{0.994} & 0.930 & 0.829 & \underline{0.992} & 0.845 & 0.673 & 0.910 & \textbf{0.994} & 0.859 & \underline{0.992} & 0.829 & 0.893 \\
overlap2 & 0.896 & 0.984 & 0.907 & 0.766 & 0.819 & 0.761 & \underline{0.985} & 0.921 & 0.708 & 0.725 & 0.469 & \textbf{0.990} \\
overlap3 & \underline{0.985} & \underline{0.985} & \underline{0.985} & \underline{0.985} & 0.969 & 0.922 & 0.978 & 0.675 & \textbf{0.986} & 0.959 & 0.657 & 0.662 \\
overlap4 & \underline{0.994} & \textbf{0.996} & 0.852 & 0.984 & 0.766 & 0.889 & 0.992 & 0.503 & 0.893 & 0.977 & 0.037 & 0.500 \\
\midrule
\textit{Mean} & \textbf{0.971} & \underline{0.936} & 0.892 & 0.842 & 0.697 & 0.662 & 0.713 & 0.860 & 0.704 & 0.874 & 0.772 & 0.716 \\
\midrule
Ecoli & \underline{0.732} & 0.661 & 0.426 & 0.497 & \textbf{0.792} & 0.717 & 0.479 & 0.649 & 0.622 & 0.607 & 0.426 & 0.440 \\
Isolet & 0.440 & 0.107 & 0.038 & 0.263 & \underline{0.515} & 0.291 & 0.272 & 0.498 & \textbf{0.571} & 0.145 & 0.052 & 0.038 \\
Sonar & \textbf{0.591} & 0.505 & 0.534 & 0.548 & 0.514 & 0.510 & 0.529 & 0.500 & \underline{0.558} & 0.534 & 0.534 & 0.534 \\
HAR Smartphones & \textbf{0.620} & 0.358 & 0.189 & 0.222 & 0.375 & 0.189 & 0.583 & 0.365 & \underline{0.600} & 0.397 & 0.356 & 0.189 \\
Wireless Indoor & 0.766 & 0.374 & 0.250 & 0.707 & 0.593 & 0.702 & \underline{0.784} & 0.776 & \textbf{0.943} & 0.346 & 0.250 & 0.250 \\
\midrule
\textit{Mean} & \underline{0.630} & 0.401 & 0.287 & 0.447 & 0.558 & 0.482 & 0.529 & 0.558 & \textbf{0.659} & 0.406 & 0.323 & 0.290 \\
\bottomrule
\end{tabular}

\end{table*}

To evaluate the effectiveness and efficiency of the complete \DSGBC{} pipeline, we compare its clustering performance and running time against the competing methods across the synthetic and real-world benchmarks in \cref{tab:main-all,tab:additional-comparison}. The critical-difference (CD) diagrams compare only the methods given $K$.

\subsubsection{Synthetic Benchmarks}
\label{sec:exp-synthetic}

Across the 26 synthetic datasets, \DSGBC{} achieves the highest mean ACC of $0.971$ among all compared methods, as shown in \cref{tab:main-all}. It attains the best or tied-best accuracy on 20 of the 26 benchmarks and remains consistent across diverse cluster geometries, noise levels, and boundary overlaps. The competing methods vary widely and lose accuracy when their geometric assumptions fail.

\begin{figure*}[!t]
\centering
\includegraphics[width=0.95\textwidth]{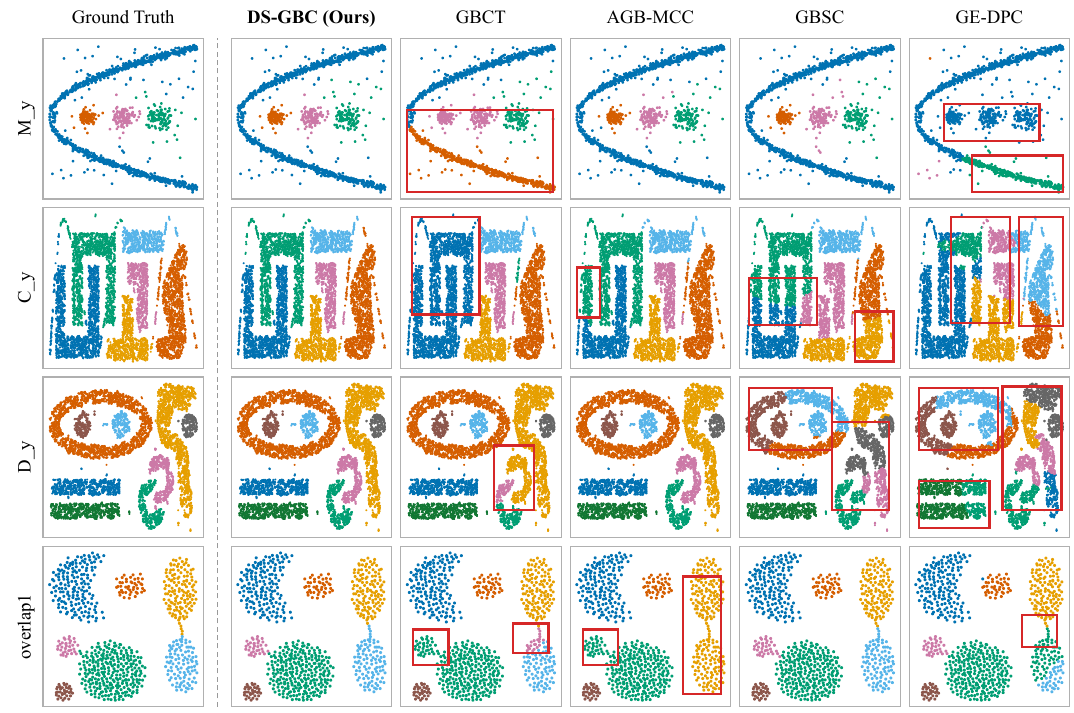}
  \caption{Partitions of five granular-ball methods on four synthetic datasets, colored by ground-truth class. Red boxes mark representative errors.}
\label{fig:qualitative-panel}
\end{figure*}

\begin{figure}[!t]
\centering
\subfloat[ACC\label{fig:cd-dev31-acc}]{\includegraphics[width=0.49\columnwidth]{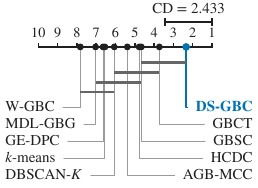}}%
\hfill
\subfloat[ARI\label{fig:cd-dev31-ari}]{\includegraphics[width=0.49\columnwidth]{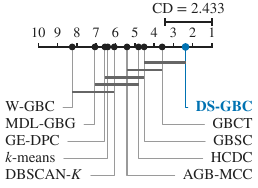}}
\caption{Critical-difference (CD) diagrams of the ten methods on the 31 development datasets. Lower average ranks are better; bars connect methods without significant differences (Nemenyi, $\alpha=0.05$).}
\label{fig:cd-dev31}
\end{figure}

The partitions in \cref{fig:qualitative-panel} illustrate why \DSGBC{} maintains this consistency across different structures. When curved or elongated clusters lie close to adjacent groups, isotropic radii and fixed shape summaries either bridge the narrow gap between distinct manifolds or break a single manifold apart. On M\_y, C\_y, and D\_y, for example, GBCT merges nearby curves and inner blobs across narrow gaps. GBSC and GE-DPC make the opposite error and break the outer ring and curved arms into separate pieces. Similarly, when clusters touch or are linked by a sparse bridge on overlap1, the competing methods merge the adjacent groups into one. By measuring member support along each pair's candidate axis and pulling boundaries back from isolated edge points, \DSGBC{} avoids both cross-cluster linking and within-cluster splitting, recovering all four target structures cleanly.

\subsubsection{Development Real-World Benchmarks}

On the five UCI development datasets, \DSGBC{} achieves a mean ACC of $0.630$ in \cref{tab:main-all}, outperforming every granular-ball baseline by a clear margin and placing second in mean ACC only to $k$-means. In higher-dimensional feature spaces, uneven spread across coordinates enlarges isotropic enclosing spheres and causes radius-based methods such as GBCT and AGB-MCC to degrade sharply on datasets like Isolet and HAR Smartphones. Projecting members along each pair's candidate axis filters out this perpendicular spread and keeps \DSGBC{} effective across all five benchmarks.

Across the 31 development datasets in \cref{tab:main-all}, \DSGBC{} achieves the lowest average rank in both ACC and ARI, as summarized by the CD diagrams in \cref{fig:cd-dev31}. Its differences from GBCT and GBSC do not exceed the critical difference in either metric. These comparisons use the settings selected on the same development set.

\subsubsection{Generalization to Held-Out Real-World Benchmarks}
\label{sec:exp-additional}

\begin{table}[!t]
\caption{ACC of the granular-ball methods on the ten held-out real-world datasets.}
\label{tab:additional-comparison}
\centering\scriptsize
\setlength{\tabcolsep}{1.35pt}
\resizebox{\columnwidth}{!}{\begin{tabular}{@{}lccccccccc@{}}
\toprule
Dataset & DS-GBC & GBCT & AGB-MCC & GBSC & MDL-GBG & W-GBC & GE-DPC & NGBC & SAGBC \\
 & \textit{(ours)} & \cite{xia2024gbct} & \cite{zhang2026agbmcc} & \cite{xie2023efficient} & \cite{xian2026mdlgbg} & \cite{xie2024wgbc} & \cite{guo2026granular} & \cite{xie2024adaptive} & \cite{wang2026sagbc} \\
\midrule
Cell & 0.800 & \textbf{0.842} & 0.815 & 0.717 & 0.691 & 0.180 & 0.751 & \underline{0.829} & 0.709 \\
Soybean & 0.571 & 0.310 & 0.281 & 0.511 & \textbf{0.611} & 0.529 & \underline{0.575} & 0.357 & 0.261 \\
Wine & \underline{0.949} & 0.893 & 0.399 & 0.787 & \textbf{0.983} & \underline{0.949} & 0.433 & 0.399 & 0.399 \\
WDBC & \underline{0.831} & 0.578 & 0.627 & 0.775 & 0.631 & \textbf{0.903} & 0.641 & 0.627 & 0.629 \\
Digits & \underline{0.670} & 0.134 & 0.102 & 0.439 & \textbf{0.790} & 0.456 & 0.283 & 0.201 & 0.102 \\
Vehicle & 0.398 & 0.371 & 0.258 & \underline{0.420} & 0.392 & \textbf{0.446} & 0.332 & 0.258 & 0.258 \\
Yeast & \textbf{0.531} & 0.317 & 0.312 & 0.386 & \underline{0.433} & 0.348 & 0.349 & 0.312 & 0.317 \\
Segment & 0.464 & 0.535 & 0.437 & 0.440 & \underline{0.581} & 0.143 & \textbf{0.660} & 0.467 & 0.429 \\
Waveform & \textbf{0.703} & 0.533 & 0.338 & \underline{0.695} & 0.690 & 0.512 & 0.428 & 0.338 & 0.338 \\
Optdigits & \underline{0.731} & 0.118 & 0.102 & 0.467 & \textbf{0.742} & 0.102 & 0.318 & 0.102 & 0.102 \\
\midrule
Mean & \textbf{0.665} & 0.463 & 0.367 & 0.564 & \underline{0.654} & 0.457 & 0.477 & 0.389 & 0.354 \\
\midrule
Mean rank & \textbf{2.55} & 5.15 & 7.40 & 3.90 & \underline{2.80} & 4.75 & 4.30 & 6.55 & 7.60 \\
\bottomrule
\end{tabular}
}
\end{table}

To verify that this effectiveness transfers to unseen data without dataset-specific tuning, we evaluate the methods in \cref{tab:additional-comparison} on the ten held-out real-world datasets using the parameters fixed on the development set. As shown in \cref{tab:additional-comparison}, \DSGBC{} achieves the highest mean ACC of $0.665$ and the best mean rank of $2.55$ among the nine granular-ball methods. Several granular-ball baselines drop sharply on the high-dimensional digit and waveform recognition tasks. There, the shared quantile level still separates adjacent classes without tuning again. NGBC and SAGBC reach mean ACC $0.389$ and $0.354$ while inferring their own cluster counts. Among the classical methods on these datasets, $k$-means reaches a higher mean ACC of $0.679$, and HCDC and DBSCAN-$K$ reach $0.617$ and $0.495$. Across all 41 datasets, \DSGBC{} attains the best overall mean rank in both ACC and ARI among all twelve methods, as detailed in \cref{tab:full-baselines-inline,tab:mean-ranks}.

\subsubsection{Computational Efficiency}
\label{sec:exp-runtime}

With far fewer retained balls than samples ($M\ll N$), \DSGBC{} computes pair-facing relations efficiently. Over the 26 synthetic and seven real-world datasets timed in \cref{tab:runtime}, \DSGBC{} takes $96.7$\,s in total, running more than twice as fast as GBCT, over three times as fast as HCDC, and an order of magnitude faster than GBSC. These timings compare the complete pipelines, whose cover construction and refinement steps also differ.

\subsection{Effect of the Pair-Facing Relation on Fixed Covers}
\label{sec:exp-ablation}

We test whether the pair-facing quantile improves clustering by changing the links between GBs. On all 41 datasets, we keep the normalized samples, retained GBs, batch merger, and refinement rules fixed, and replace only the maximum-support gap $g_1$ with $g_q$. Both relations use the same candidate axis, so the comparison isolates the choice of facing boundary. We first examine the nearest-neighbor links between GBs and then evaluate the partition of retained non-noise samples after batch merging. Its scores before refinement are the core scores, and the final scores cover all samples after refinement.

\begin{table}[!t]
\caption{Core ACC and ARI of $g_1$ and $g_q$ on the 41 fixed covers.}
\label{tab:member-information-core}
\centering\footnotesize
\setlength{\tabcolsep}{3pt}
\begin{tabular}{lrrrrc}
\toprule
& \multicolumn{2}{c}{ACC} & \multicolumn{2}{c}{ARI} & ACC ($g_q$ vs. $g_1$) \\
\cmidrule(lr){2-3}\cmidrule(lr){4-5}
Collection & $g_1$ & $g_q$ & $g_1$ & $g_q$ & Wins/Ties/Losses \\
\midrule
Synthetic & 0.9336 & 0.9537 & 0.9197 & 0.9457 & 3/20/3 \\
Real-world & 0.4940 & 0.6027 & 0.2586 & 0.3887 & 12/0/3 \\
\midrule
All & 0.7728 & 0.8253 & 0.6778 & 0.7419 & 15/20/6 \\
\bottomrule
\end{tabular}

\end{table}

\begin{figure}[!t]
\centering
\subfloat[]{\includegraphics[width=0.49\columnwidth]{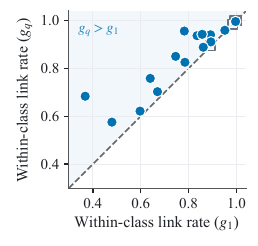}\label{fig:relation-proposals}}%
\hfill
\subfloat[]{\includegraphics[width=0.49\columnwidth]{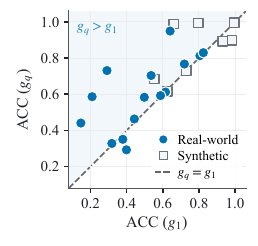}\label{fig:relation-core-acc}}
\caption{Fixed-cover comparison of $g_1$ and $g_q$ across the 41 datasets: (a) within-class nearest-neighbor link rate; (b) ACC after batch merging. Points above the dashed diagonal favor $g_q$.}
\label{fig:relation-substitution}
\end{figure}

At the local level, each GB selects the neighbor with the smallest relation value. For evaluation, each GB takes the majority ground-truth class of its members. The within-class link rate is the fraction of nearest-neighbor links joining GBs of the same class, counting only links with a ground-truth class at both ends. Almost all real-world covers lie above the diagonal in \cref{fig:relation-proposals}, and their mean cross-class link rate falls from $0.243$ to $0.163$. The quantile boundary thus more often connects GBs within the same class.

The resulting partitions show whether this local improvement carries through batch merging. Both mean ACC and ARI increase in \cref{tab:member-information-core}, with most of the gain coming from the real-world covers. Their mean ACC rises from $0.494$ to $0.603$, while most synthetic covers retain the same ACC in \cref{fig:relation-core-acc}. With the cover and merger unchanged, the gain before refinement isolates the contribution of the relation.

\subsection{Boundary Controls and Alternative Relations}
\label{sec:exp-controls}

\begin{table}[!t]
\caption{Boundary controls on the ten held-out real-world datasets.}
\label{tab:member-information-controls}
\centering\footnotesize
\setlength{\tabcolsep}{3pt}
\begin{tabular}{lrrrr}
\toprule
& \multicolumn{2}{c}{Core} & \multicolumn{2}{c}{Final} \\
\cmidrule(lr){2-3}\cmidrule(lr){4-5}
Relation & ACC & ARI & ACC & ARI \\
\midrule
Maximum-support gap $g_1$ & 0.4963 & 0.2467 & 0.5365 & 0.2959 \\
Fixed shrinkage & 0.5064 & 0.2795 & 0.5605 & 0.3343 \\
Radial quantile & 0.5382 & 0.3173 & 0.5424 & 0.3283 \\
Pair-facing gap $g_q$ & 0.6279 & 0.4057 & 0.6649 & 0.4554 \\
\bottomrule
\end{tabular}

\end{table}

\begin{figure}[!t]
  \centering
  \includegraphics[width=0.76\columnwidth]{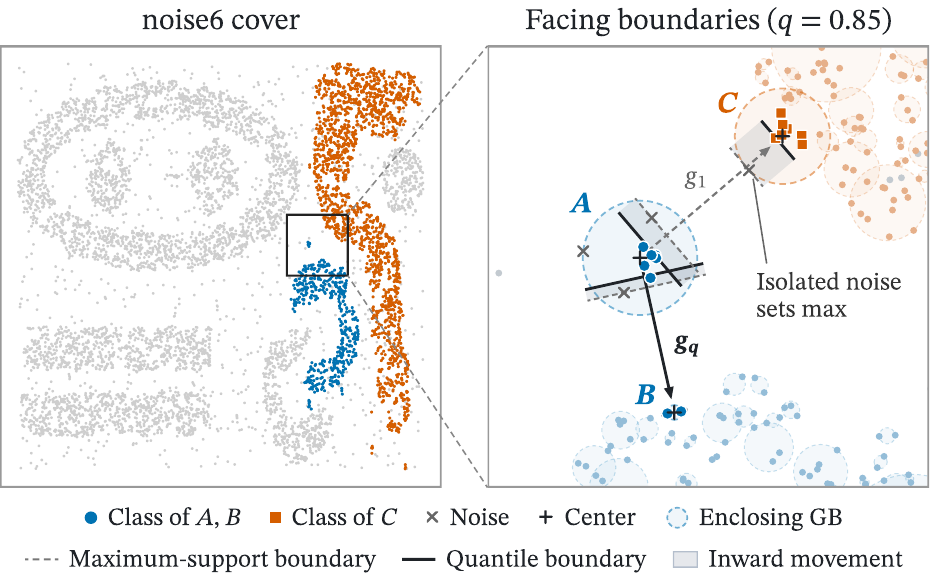}
  \caption{Nearest neighbor of $A$ on a noise6 cover under $g_1$ and $g_q$.}
  \label{fig:connectivity-order}
\end{figure}

To examine whether simpler boundary rules reproduce this gain, we test two controls on the same fixed covers, with settings chosen on the development set and given in \cref{app:supporting-results}. Fixed shrinkage retains the candidate axis and scales both farthest projections by a common factor, as in CURE. The radial quantile omits that axis and applies the same quantile level to member-to-center distances. On the ten held-out real-world datasets, which played no part in choosing these settings, they raise Core ACC over $g_1$ by only $1.0$ and $4.2$ percentage points against $13.2$ for $g_q$, as reported in \cref{tab:member-information-controls}. The same gap holds in Final ACC and ARI, showing that both components are needed. A case on noise6 illustrates why uniform scaling fails, as shown in \cref{fig:connectivity-order}. Although $A$ and $B$ share a class, an isolated noise member of $C$ causes $g_1$ and fixed shrinkage to link $A$ to $C$. In contrast, $g_q$ moves the boundary of $C$ back to its interior members and links $A$ to $B$.

\begin{table}[!t]
\caption{Final ACC and ARI of six relations between GBs on the development datasets.}
\label{tab:relation-ablation}
\centering
\footnotesize
\setlength{\tabcolsep}{3pt}
\begin{tabular}{lcccc}
\toprule
Relation & \multicolumn{2}{c}{Synthetic} & \multicolumn{2}{c}{Real-world} \\
\cmidrule(lr){2-3}\cmidrule(lr){4-5}
 & ACC & ARI & ACC & ARI \\
\midrule
Center distance & 0.9241 & 0.9009 & 0.5776 & 0.3553 \\
Isotropic gap $\DX$ & 0.9478 & 0.9357 & 0.4968 & 0.2417 \\
Enclosing ellipsoid $g_{\mathrm{ell}}$ & 0.9468 & 0.9373 & 0.5037 & 0.2644 \\
Maximum-support gap $g_{1}$ & 0.9590 & 0.9512 & 0.4990 & 0.2802 \\
Pair-facing gap $g_q$ & \textbf{0.9715} & \textbf{0.9620} & \underline{0.6300} & \underline{0.4281} \\
Exact set distance $\Dset$ & \underline{0.9652} & \underline{0.9569} & \textbf{0.6426} & \textbf{0.4570} \\
\bottomrule
\end{tabular}

\end{table}

Replacing $g_q$ with alternative relations on the fixed development covers reveals the same weakness, as reported in \cref{tab:relation-ablation}. On the five UCI datasets, $\DX$, the enclosing-ellipsoid gap $g_{\mathrm{ell}}$, and $g_1$ all fall near $0.50$ in ACC, well below center distance at $0.578$, since each removes an extent set by the farthest members. In contrast, $g_q$ reaches $0.630$ and leads all six relations on the synthetic benchmarks. Exact set distance $\Dset$ scores slightly higher on those five datasets at $0.643$.

\subsection{Verification of Exact Recovery on Class-Pure Covers}
\label{sec:exp-recovery}

To evaluate the recovery guarantee of \cref{thm:batch}, we examine the 15 class-pure covers among the 26 synthetic datasets, where each retained GB contains a single ground-truth class and the class labels define a target partition over the balls. The separation margin of a relation is its smallest link weight between targets minus the largest edge weight in the minimum spanning trees of the targets, and it is positive exactly under strict separation. Replacing $g_1$ with $g_q$ enlarges this margin on nine covers and yields the largest mean margin across the 15, as reported in \cref{tab:recovery-conditions}. Under $g_q$, every cover still holds more than $K$ groups after the initial round and after the first component round, so recovery can only come from the third condition of the theorem. All ten strictly separated covers satisfy this condition and recover their target partitions exactly. Two additional covers with nonpositive margins also recover their targets, a case outside the strict-separation setting.

\begin{table}[!t]
\caption{Separation margins and recovery on the 15 class-pure covers. Group counts, condition 3 of \cref{thm:batch}, and exact recovery refer to $g_q$.}
\label{tab:recovery-conditions}
\centering\scriptsize
\setlength{\tabcolsep}{3pt}
\renewcommand{\arraystretch}{0.84}
\begin{tabular}{@{}lrrrrrcc@{}}
\toprule
Dataset & \multicolumn{3}{c}{Separation margin} & \multicolumn{2}{c}{Groups} & Cond.~3 & Exact \\
\cmidrule(lr){2-4}\cmidrule(lr){5-6}
 & $\DX$ & $g_{1}$ & $g_q$ & Initial & Round 1 & & \\
\midrule
\multicolumn{8}{@{}l}{\emph{Strict separation}} \\
A\_y & \underline{+0.0163} & +0.0157 & \textbf{+0.0202} & 140 & 38 & yes & yes \\
B\_y & +0.0129 & \underline{+0.0145} & \textbf{+0.0147} & 518 & 92 & yes & yes \\
E\_y & \underline{+0.0667} & \textbf{+0.0709} & +0.0658 & 150 & 41 & yes & yes \\
H\_y & \underline{+0.0263} & +0.0259 & \textbf{+0.0311} & 19 & 8 & yes & yes \\
I\_y & \underline{+0.2847} & \textbf{+0.2850} & +0.2839 & 101 & 21 & yes & yes \\
J\_y & +0.0083 & \underline{+0.0151} & \textbf{+0.0328} & 75 & 21 & yes & yes \\
K\_y & \underline{+0.1011} & +0.0975 & \textbf{+0.1175} & 117 & 29 & yes & yes \\
L\_y & +0.0466 & \underline{+0.0492} & \textbf{+0.0547} & 295 & 88 & yes & yes \\
N\_y & \underline{+0.0193} & \textbf{+0.0212} & +0.0186 & 83 & 20 & yes & yes \\
O\_y & +0.0157 & \underline{+0.0163} & \textbf{+0.0166} & 574 & 151 & yes & yes \\
\multicolumn{8}{@{}l}{\emph{Nonpositive margin}} \\
C\_y & \underline{-0.0952} & \textbf{-0.0944} & -0.0955 & 686 & 196 & no & no \\
D\_y & \textbf{-0.0669} & \underline{-0.0681} & -0.0730 & 675 & 198 & no & no \\
G\_y & \textbf{-0.0364} & \underline{-0.0389} & -0.0462 & 107 & 35 & yes & yes \\
M\_y & -0.0147 & \underline{-0.0141} & \textbf{-0.0125} & 107 & 28 & yes & yes \\
overlap4 & -0.0992 & \underline{-0.0990} & \textbf{-0.0985} & 181 & 45 & no & no \\
\midrule
\emph{Mean} & +0.0190 & \underline{+0.0198} & \textbf{+0.0220} & \multicolumn{4}{c}{---} \\
\bottomrule
\end{tabular}

\end{table}

\subsection{Dependence on Cover Granularity and Merging Strategy}
\label{sec:exp-dependence}

\begin{figure}[!t]
\centering
\captionsetup[subfloat]{farskip=2pt,captionskip=1pt}%
\subfloat[]{\includegraphics[width=0.52\columnwidth]{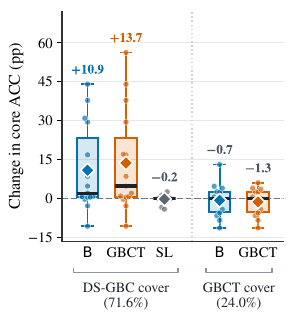}\label{fig:cover-merger-box}}%
\hfill
\subfloat[]{\includegraphics[width=0.42\columnwidth]{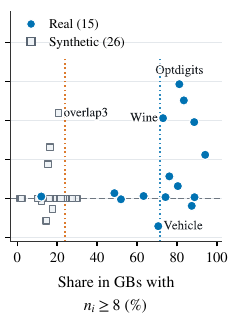}\label{fig:cover-merger-share}}
\caption{Core ACC gain from $g_1$ to $g_q$. (a) Real-world covers of \DSGBC{} (15) and GBCT (14) under the batch merger $\mathsf B$, the GBCT merger, and single linkage (SL); diamonds mark means. (b) Gain on each \DSGBC{} cover against the share of samples in GBs with $n_i\geq8$ (Spearman $\rho=0.39$, $p=0.011$); dotted lines mark the real-world means of both covers.}
\label{fig:cover-merger-effects}
\end{figure}

\begin{figure*}[!t]
\centering
\captionsetup[subfloat]{farskip=2pt,captionskip=1pt}%
\includegraphics[width=0.687\textwidth]{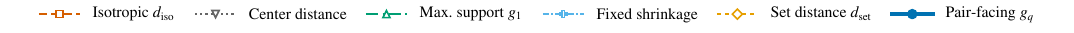}\\[-4pt]
\subfloat[]{\includegraphics[width=0.255\textwidth]{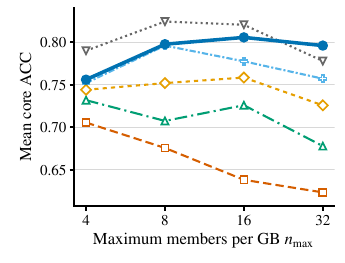}\label{fig:stress-size}}%
\hspace{0.013\textwidth}%
\subfloat[]{\includegraphics[width=0.255\textwidth]{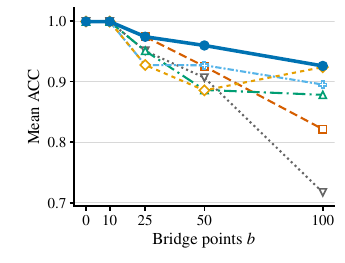}\label{fig:stress-bridges}}%
\hspace{0.013\textwidth}%
\subfloat[]{\includegraphics[width=0.255\textwidth]{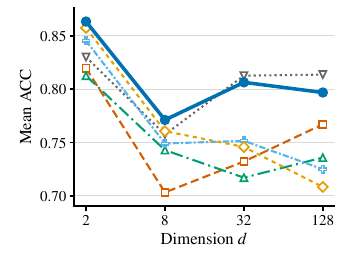}\label{fig:stress-dims}}
  \caption{Mean ACC of the six relations under (a) varying maximum members per GB, (b) sparse bridges, and (c) irrelevant dimensions.}
\label{fig:extreme-support}
\end{figure*}

To examine how cover granularity and the merging strategy affect $g_q$, we pair our energy-bisection cover and the finer cover of GBCT with both round-based mergers and single linkage in \cref{fig:cover-merger-effects} and \cref{tab:cover-merger}. On the \DSGBC{} real-world covers, replacing $g_1$ with $g_q$ raises mean core ACC by $10.9$ and $13.7$ percentage points under the two round-based mergers. The same replacement changes little on the finer cover, as shown in \cref{fig:cover-merger-box}. This difference aligns with \cref{fig:cover-merger-share}, where gains across all 41 datasets tend to grow with the share of samples held in GBs of at least eight members. Even on the \DSGBC{} covers, switching from round-based merging to single linkage removes nearly all of this advantage over $g_1$, showing that both sufficiently large balls and round-based merging are needed.

\subsection{Granule Capacity and Robustness to Perturbations}
\label{sec:exp-stress}

To test the role of granule capacity directly, we build generic 2-means covers on the 41 datasets with varying upper limits on the members per GB and compare all six relations in \cref{fig:stress-size}. With small caps, $g_q$ tracks fixed shrinkage closely while center distance leads. Larger balls hold enough interior members for $g_q$ to separate clearly. At the largest cap, $g_q$ attains the highest mean core ACC overall and exceeds $g_1$ by $11.8$ percentage points. We further evaluate robustness under the complete pipeline against two structural perturbations, starting with sparse noise bridges placed between two blobs or two moons. As the bridges grow denser, competing relations chain across the gap, while $g_q$ maintains the highest or tied-highest mean ACC across all bridge counts in \cref{fig:stress-bridges}. When the 26 synthetic datasets are embedded into noisy higher-dimensional spaces, $g_q$ likewise outperforms every other boundary-based relation across all tested dimensions and falls slightly below center distance only at $d=32$ and $128$, as shown in \cref{fig:stress-dims}.

\subsection{Parameter Sensitivity}
\label{sec:exp-sensitivity}

\begin{figure}[!t]
\centering
\captionsetup[subfloat]{farskip=2pt,captionskip=1pt}%
\subfloat[]{\includegraphics[width=0.49\columnwidth]{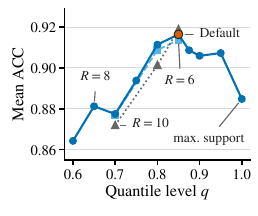}\label{fig:sensitivity-q}}
\hfil
\subfloat[]{\includegraphics[width=0.49\columnwidth]{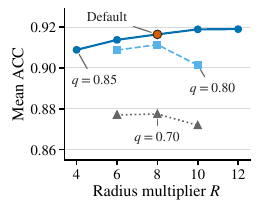}\label{fig:sensitivity-r}}
\caption{Mean ACC on the 31 development datasets over 18 sampled $(q,R)$ settings: (a) against $q$; (b) against $R$.}
\label{fig:parameter-sensitivity-q}
\end{figure}

We assess sensitivity to the quantile level $q$ and radius multiplier $R$ across 18 sampled settings on the 31 development datasets in \cref{fig:parameter-sensitivity-q}. Accuracy remains stable over a broad region around the default $(0.85,8)$. At $R=8$, mean ACC changes by about one percentage point across $q\in[0.80,0.95]$ and stays above the maximum-support baseline at $q=1$. Smaller values of $q$ reduce accuracy, as shown in \cref{fig:sensitivity-q}. At $q=0.85$, varying $R$ from $4$ to $12$ yields a similarly narrow spread in \cref{fig:sensitivity-r}, indicating that \DSGBC{} does not depend on fine tuning.

\section{Conclusion}
\label{sec:conclusion}

This paper revisited the relation that decides which granular balls are joined into one cluster. Most existing relations rely on each ball's center and isotropic radius, so balls from different clusters can look close. \DSGBC{} instead compares two balls through the distribution of each ball's members toward the other. Spread in other directions therefore no longer enlarges a ball toward its neighbors, and outlying samples have less influence. We proved that this relation captures member-distribution information beyond enclosing geometry.

Across 41 datasets, \DSGBC{} achieves the best mean rank among all twelve methods in both ACC and ARI, and it leads all granular-ball baselines on the ten datasets held out from tuning. Ablation studies confirm that the pair-facing relation improves accuracy, and that both its facing direction and its upper quantile contribute to this gain. Future work will reduce the quadratic cost of building the cover, generate balls with enough members to estimate the upper quantile reliably, and select the quantile level without ground-truth labels.

\bibliographystyle{IEEEtran}
\bibliography{references}

\clearpage
\appendices
\raggedbottom
\crefalias{section}{appendix}
\crefalias{subsection}{appendix}

\section{Implementation Details}
\label{app:runtime}

Three of the thresholds below were selected on the development set together with $q$ and $R$, namely the split threshold $20$, the sparse-filter fraction $0.2$, and the small-group fraction $0.1$, as listed in \cref{supp:tab:selected-configs}. Every other constant is fixed in advance and shared by all datasets.

\subsection{Cover Construction}
\label{app:cover-runtime}

We split the min-max normalized samples from the top down. Any GB with more than three samples is a candidate for splitting. Starting from its two farthest members, every member joins the child with the smaller energy cost in \cref{eq:energy-cost}, and we repeat these assignments until they stop changing or for at most 50 rounds. For a GB with more than 20 samples, we accept the split whenever both children are nonempty. Each GB needs enough members to represent its local region, so a smaller GB of 4 to 20 samples stays whole unless its two candidate halves are clearly separated. Such a split is accepted only when both children keep at least two members and, in addition, their centers lie farther apart than the larger child radius or the parent radius exceeds 1.5 times the larger child radius.

Once splitting ends, a few checks keep the cover compact. If the distance from a member to its center exceeds the mean member distance by more than 2.5 standard deviations, we reassign that member to the GB of its nearest non-outlier neighbor. We then split again any GB whose radius exceeds $R$ times the median initial radius, which limits how far one ball can extend along a thin structure. Finally, links through sparse GBs can bridge separate clusters, so we keep GB $i$ only when its member-to-radius ratio $n_i/r_i$ reaches $0.2$ times the mean ratio. This ratio matches the official GBCT code \cite{xia2024gbct}, and Eq.~(7) of that paper writes $|A_i|/r_i^d$ instead. Zero-radius GBs pass this filter, and their ratios are left out of the mean. The samples of removed GBs and all single-member GBs are set aside until the final labeling.

\Cref{alg:core} accepts the final cover only when it holds at least $K$ GBs with pairwise distinct centers, since coincident centers define no candidate axis.

\subsection{Linear Sample Quantile}
\label{app:quantile}

The facing extent in \cref{def:gap} uses the linear sample quantile. For $t\geq2$ sorted values $z_{(1)}\leq\cdots\leq z_{(t)}$ and $q\in(0,1)$, it interpolates between two neighboring values,
\begin{equation}
 Q_q(z)=(1-\theta)z_{(\lambda+1)}+\theta z_{(\lambda+2)},
\label{eq:linear-quantile}
\end{equation}
where $\lambda=\lfloor q(t-1)\rfloor$ and $\theta=q(t-1)-\lambda$. At $q=1$ we set $Q_1(z)=z_{(t)}$, and a single value $z_{(1)}$ is its own quantile for every $q$. A one-member GB $C$ therefore has $h_C^q=h_C^1=0$, since its only member sits at the center and projects to zero.

\subsection{Batch Merging}
\label{app:batch-merge}

The merger depends only on the order of the link weights, so one common shift turns the gaps into non-negative weights without changing any merge,
\begin{equation}
 W_{q,ij}=g_q(A_i,A_j)+\beta_q\ \ (i\neq j),\qquad W_{q,ii}=0,
\label{eq:shift}
\end{equation}
where $\beta_q=\max(0,-\min_{i<j}g_q(A_i,A_j))$ is the smallest shift that makes every entry non-negative. The shifted matrix stays symmetric. \Cref{alg:batch} lists the rounds of $\mathsf B$, with the diagonal set to $+\infty$ so that no GB links to itself. Ties in a nearest-neighbor choice go to the smallest index, and rows with equal minimum values keep their current order when sorted.

\begin{algorithm}[!t]
\caption{Batch merging with a check on the number of groups}
\label{alg:batch}
\begin{algorithmic}[1]
\REQUIRE Symmetric relation matrix $W\in\mathbb{R}^{M\times M}$ with $+\infty$ diagonal, cluster count $K$, member counts $(n_i)$.
\IF{$M<K$}
  \RETURN invalid cover.
\ENDIF
\IF{$M=K$}
  \RETURN the $M$ single-ball components.
\ENDIF
\STATE For each GB $i$, choose $j_i = \arg\min_{j\neq i} W_{ij}$.
\STATE Let $L_0$ be the connected components of $\{\{i,j_i\}\}_{i=1}^{M}$.
\IF{$|L_0|=K$}
  \RETURN $L_0$.
\ENDIF
\IF{$|L_0|<K$}
  \RETURN \textsc{SplitBack}$(L_0,K)$.
\ENDIF
\STATE $L\leftarrow L_0$; $t\leftarrow0$.
\WHILE{$|L|>K$}
  \STATE $\bar W_{ab}\leftarrow\min_{i\in G_a,j\in G_b}W_{ij}$ for components $G_a\neq G_b$ of $L$, and $\bar W_{aa}\leftarrow+\infty$.
  \STATE $L_{\mathrm{old}}\leftarrow L$.
  \STATE Each component chooses its nearest neighbor.
  \IF{$t=0$}
    \STATE Retain all directed nearest-neighbor links.
  \ELSE
    \STATE Stable-sort component rows by their row minimum values in ascending order.
    \STATE Retain the first $|L|-K$ directed links; leave all other components unlinked.
  \ENDIF
  \STATE $L\leftarrow$ connected components of the retained links; $t\leftarrow t+1$.
  \IF{$|L|<K$}
    \STATE $L\leftarrow L_{\mathrm{old}}$.
    \WHILE{$|L|>K$}
      \STATE Merge the component pair with the smallest weight overall in $\bar W$ and update $\bar W$.
    \ENDWHILE
    \RETURN $L$.
  \ENDIF
\ENDWHILE
\RETURN $L$.
\end{algorithmic}
\end{algorithm}

When the initial round already leaves fewer than $K$ components, $\textsc{SplitBack}(L,K)$ cuts components apart until exactly $K$ remain. In each step, it takes the component with the most retained samples among those holding at least two GBs, breaking ties by the smallest GB index. It then cuts the largest-weight edge of that component's minimum spanning tree under $W$, breaking ties by the smallest endpoint indices. Each cut adds one component, and $K\le M$ guarantees that a component that can still be split exists, so the loop ends at exactly $K$ components. Every choice depends only on $W$ and the member counts, which makes the procedure deterministic. Under the assumptions of \cref{thm:batch}, the initial partition already has at least $K$ components, so split-back never runs there.

\subsection{Boundary Refinement}
\label{app:correction}

Refinement keeps $K$ groups while it fixes small groups and splits overly large ones, as described in \cref{sec:labels}. Throughout, $N_r=\sum_i n_i$ counts the retained samples, and the size of a group is the number of samples in its GBs.

The first step works on the GB graph. Groups with fewer than $\mu_{\min}=0.1\,N_r/K$ samples are too small to stand for a cluster, so we merge each of them into the group to which it has the smallest entry of $W_q$. To restore $K$ groups, we then cut one group at the largest-weight edge of its minimum spanning tree under $W_q$. Among the groups whose cut leaves at least $\mu_{\min}$ samples in each part, we cut the one with the largest such edge. If no group qualifies, we reverse the merge. This repair runs at most eight times.

The second step turns to the members. A group counts as a fragment when its size is at most $\max(6,\lfloor0.05\,N_r/K\rfloor)$ and as large when its size is at least $1.5\,N_r/K$. One operation splits a large group into two parts of size at least $\max(20,0.25\,N_r/K)$ and attaches a fragment to a neighboring group. We allow it only when at least $60\%$ of the fragment's samples lie at least as close to the receiving group as to any other group. The gain of the operation is the energy statistic between the two new parts minus that between the fragment and the receiving group. For member sets of sizes $n_A$ and $n_B$, this statistic is $n_An_B\,\mathcal E(\widehat P_A,\widehat P_B)/(2(n_A+n_B))$, which is the exact change in within-cluster energy dispersion $\frac{1}{2n}\sum_{x,y}\lVert x-y\rVert_2$ upon merging the two sets, with the energy distance $\mathcal E$ defined below. We apply the allowed operation with the largest positive gain, at most twelve times, and the number of groups stays $K$.

A large group can be split along two paths. The energy path repeats energy-cost assignments, starting from the two GBs of the group with the largest gap. The mirrored-interface energy (MIE) path collects spectral splits, a cut of the largest-weight spanning-tree edge, and further splits that order the GBs along graph-Laplacian eigenvectors, and it ranks them by the MIE score defined next. Its spectral and eigenvector splits use the kernel $\exp(-\max(W_{q,ij},0)/\sigma)$, where $\sigma$ is the median nearest-neighbor entry within the group, so they depend on the shifted weights in \cref{eq:shift}. Every other step depends only on the order of $W_q$. Of the two resulting partitions, we keep the one with the larger minimum group weight under $W_q$, defined in \cref{sec:merge}, and ties go to the energy path. Finally, each set-aside sample takes the label of its nearest retained sample.

The MIE score tests whether a candidate cut separates two different member distributions near the cut. For a split of one group into sides $A$ and $B$, the candidate interfaces are the GB pairs that have the smallest half of the relation entries between the two sides. Farthest-point sampling of their midpoints keeps up to five of these pairs as anchors. Each anchor defines a local window through the midpoint $p$ of its two centers and the unit normal $u$ between them. Starting from $p$, each side accumulates its GBs in order of center distance to $p$ until it reaches either 16 GBs or at least 8 GBs containing at least 24 members in total, stopping earlier if the side has fewer GBs. Writing $r_A$ and $r_B$ for the center distances from $p$ to the last GB added on each side, the local window is the ball of radius $r_e=\max(r_A,r_B)$ centered at $p$. Inside the window, each side's cutoff is its 24th-smallest normal depth, or its largest depth if it has fewer than 24 members. The local sets $F_A$ and $F_B$ keep members no deeper than the larger cutoff. Reflecting side $A$ across the boundary puts both sides in the same coordinates,
\begin{align*}
 \xi_A(x)&=\bigl(-u^\top(x-p),\,V^\top(x-p)\bigr),\quad x\in F_A,\\
 \xi_B(y)&=\bigl( u^\top(y-p),\,V^\top(y-p)\bigr),\quad y\in F_B,
\end{align*}
where the columns of $V$ form an orthonormal basis perpendicular to $u$. We center the combined coordinates at their median, divide them by $1.4826$ times the median absolute deviation, and evenly subsample each side to at most 64 members. The local score is
\[
 E_{\mathrm{loc}}=\frac{t_A t_B}{t_A+t_B}\,\mathcal E(\widehat P_A,\widehat P_B),
\]
where $\widehat P_A$ and $\widehat P_B$ are the empirical distributions of the $t_A$ and $t_B$ remaining members, and $\mathcal E(P_A,P_B)=2\mathbb E\lVert Z-Y\rVert_2-\mathbb E\lVert Z-Z'\rVert_2-\mathbb E\lVert Y-Y'\rVert_2$ is the energy distance \cite{sejdinovic2013equivalence}, with independent $Z,Z'\sim P_A$ and $Y,Y'\sim P_B$. Here $E_{\mathrm{loc}}$ is the standard two-sample energy statistic, without the factor $1/2$ of the dispersion change above. Candidate splits are compared only through the order and ratios of their scores, so this factor has no effect. A large score means that the two sides differ near the boundary, and the MIE score of a split is the median of its local scores.

When the MIE path splits a large group, it considers the spectral split, the cut of the largest-weight spanning-tree edge, and up to twelve Laplacian-ordering splits, in this order and within the part-size limit above. It keeps the first valid candidate unless the highest-scoring candidate reaches at least $1.3$ times the score of that first candidate. Some candidates receive no score. An anchor gives no local score when either side holds fewer than six members, and a split has no MIE score when none of its anchors gives one. If the first valid candidate has no score or a non-positive score, the highest-scoring candidate is kept. If no candidate has a score, the first valid one is kept.

\section{Formal Results and Proofs}
\label{app:proofs}

Throughout this appendix, $A$ and $B$ denote GBs with distinct centers, and $u=u_{AB}$ points along their candidate axis.

\subsection{Member Distributions}
\label{app:distribution-information}

\begin{proposition}[Member distributions and connection preferences]
\label{prop:distribution-information}
There exist a quantile level $q\in(0,1)$ and two finite covers in $\mathbb R^2$ with the following properties. Corresponding GBs have identical member counts, centers, enclosing radii, covariance matrices, and convex hulls. The two covers have the same center-distance, isotropic-gap, maximum-support, and exact set-distance matrices. However, the nearest neighbor of some GB under $g_q$ differs between the two covers.
\end{proposition}

The proof builds two covers that differ only in the interior members of one GB.

\begin{IEEEproof}
For a finite set $V$ of positive offsets and a center coordinate $c$, let
\begin{equation*}
 \mathcal P(V,c)=\{(c+\sigma v,\,0.2\sigma'):v\in V,\ \sigma,\sigma'\in\{-1,1\}\}.
\end{equation*}
This places each offset to the left and right of $c$, on two horizontal lines at heights $\pm0.2$. We use the offsets
\begin{align*}
 V_L&=\{11,12,13,14,20\}/20,\\
 V_H&=\{2,3,16,19,20\}/20,\\
 V_C&=\{7,10,15,16,20\}/20.
\end{align*}
Both covers contain $A=\mathcal P(\{0.1\},0)$, $C=\mathcal P(V_C,-3)$, and $D=\mathcal P(\{0.1\},-5.9)$. The first cover adds $B_L=\mathcal P(V_L,3)$, and the second adds $B_H=\mathcal P(V_H,3)$.

\emph{Equal summaries.} Both versions of $B$ have 20 members and center $(3,0)$ by symmetry. Their largest offset is 1, so both have radius $\sqrt{1.04}$ and convex hull $[2,4]\times[-0.2,0.2]$. The two five-element offset sets share the same sum of squares, $1030/400$, and each offset appears four times among the 20 members, so both covariance matrices equal $\operatorname{diag}(0.515,0.04)$. The other balls are identical. Equal centers and radii give equal center-distance and isotropic-gap matrices, and equal hulls give equal maximum-support matrices. Every ball contains the four corners of its rectangular hull, and the closest points of two rectangles are corresponding corners, so all set distances are equal as well.

\emph{Different quantile gaps.} Take $q=0.85$. Along the horizontal axis, each signed offset of $B$ appears twice among its 20 projections. The quantile position is $0.85\times19=16.15$, and both neighboring sorted values equal $0.70$ in $B_L$ and $0.95$ in $B_H$. The facing extents of $A$ and $C$ are $0.10$ and $0.80$. Therefore
\begin{align*}
 g_{0.85}(A,B_L)&=2.20,& g_{0.85}(A,B_H)&=1.95,\\
 g_{0.85}(A,C)&=2.10,& g_{0.85}(A,D)&=5.70.
\end{align*}
In the first cover, the nearest neighbor of $A$ is $C$. In the second, it is $B$.
\end{IEEEproof}

\subsection{Inward Movement of the Quantile Boundary}
\label{app:quantile-increment}

Lowering $q$ below one moves each facing boundary inward. For a GB $C$ and a unit direction $v$, this inward movement is $s_C^q(v)=h_C^1(v)-h_C^q(v)$, and it is zero for a one-member GB by \cref{eq:linear-quantile}.

Now let $n_C\geq2$ and write the sorted projections as $y_1^C\leq\cdots\leq y_{n_C}^C$. At $q=1$, the extent is the largest projection and the inward movement is zero. For $0<q<1$, \cref{eq:linear-quantile} places the quantile at position $q(n_C-1)$. With $\lambda_C=\lfloor q(n_C-1)\rfloor$ and $\theta_C=q(n_C-1)-\lambda_C\in[0,1)$, we have $0\leq\lambda_C\leq n_C-2$ and
\begin{equation}
h_C^q(v) = (1-\theta_C)y^C_{\lambda_C+1} + \theta_C y^C_{\lambda_C+2}.
\end{equation}
Splitting the maximum with the same two weights gives
\begin{equation}
s_C^q(v) = (1-\theta_C)(y^C_{n_C}-y^C_{\lambda_C+1}) + \theta_C(y^C_{n_C}-y^C_{\lambda_C+2}).
\label{eq:linear-deficit}
\end{equation}
Both differences are non-negative because the projections are sorted, and both weights are non-negative, so $s_C^q(v)\geq0$. Writing $S_q(A,B)=s_A^q(u_{AB})+s_B^q(u_{BA})$ and substituting $h_C^q=h_C^1-s_C^q$ into \cref{eq:gap} for both balls gives
\begin{equation}
 g_q(A,B)=g_1(A,B)+S_q(A,B),
\label{eq:deficit-pair}
\end{equation}
which restates \cref{eq:gap-split} for a pair.

\subsection{Closed Form for Small Granular Balls}
\label{app:small-granule}

\begin{proposition}[Closed form for small GBs]
\label{prop:small-granule}
Let $q\in(0,1)$ and let $C$ contain $n_C\geq2$ members with
\begin{equation}
 q\geq\frac{n_C-2}{n_C-1},
 \qquad\text{equivalently}\qquad
 n_C\leq\frac{2-q}{1-q}.
\label{eq:size-range}
\end{equation}
Let $\Delta_C(v)=y^C_{n_C}-y^C_{n_C-1}$ be the spacing between the two largest projections. Then
\begin{equation}
 s_C^q(v)=(1-q)(n_C-1)\Delta_C(v).
\label{eq:closed-form-app}
\end{equation}
If both GBs of a pair satisfy \cref{eq:size-range}, then
\begin{multline}
 g_q(A,B)=g_1(A,B) \\
 +(1-q)\bigl[(n_A-1)\Delta_A(u_{AB})
 +(n_B-1)\Delta_B(-u_{AB})\bigr].
\label{eq:pencil}
\end{multline}
\end{proposition}

\begin{IEEEproof}
The condition $n_C\leq(2-q)/(1-q)$ is the same as $(1-q)(n_C-1)\leq1$, that is, $q(n_C-1)\geq n_C-2$. Since also $q(n_C-1)<n_C-1$, the quantile position satisfies
\begin{equation}
n_C-2 \leq q(n_C-1) < n_C-1 .
\end{equation}
So $\lambda_C=n_C-2$, and the quantile interpolates the two largest projections. Its weights are $\theta_C=q(n_C-1)-(n_C-2)$ and
\begin{equation}
1-\theta_C = (1-q)(n_C-1).
\end{equation}
In \cref{eq:linear-deficit}, the second term becomes zero because $\lambda_C+2=n_C$, and the first term is
\begin{equation}
s_C^q(v) = (1-\theta_C)(y^C_{n_C}-y^C_{n_C-1}) = (1-q)(n_C-1)\Delta_C(v).
\end{equation}
Substituting both inward movements into \cref{eq:deficit-pair} gives \cref{eq:pencil}.
\end{IEEEproof}

Beyond this range, both interpolation ranks lie below the maximum, so the largest projection no longer enters the quantile interpolation. At the selected level $q=0.85$, the closed form covers GBs with two to seven members. With two members, the centered projections are opposite, which gives $h_C^q=(2q-1)h_C^1$, the fixed shrinkage with factor $0.7$ used as a control in \cref{sec:exp-controls}.

The decomposition \cref{eq:deficit-pair} also gives the exact condition for the reversal described in \cref{sec:gap}. Take an edge $e$ inside one cluster and an edge $f$ between two clusters with $g_1(f)<g_1(e)$, so the maximum-support gap prefers $f$. Subtracting \cref{eq:deficit-pair} for the two edges shows that $g_q(e)<g_q(f)$ exactly when
\begin{equation}
 S_q(f)-S_q(e)>g_1(e)-g_1(f),
\label{eq:reversal-app}
\end{equation}
that is, when the extra growth of $f$ exceeds its lead under $g_1$.

\subsection{Strict Separation and Initial Components}

Exact recovery compares the link weights inside the target clusters with those between them. Let $\mathcal T=\{T_1,\ldots,T_K\}$ be a target partition of the GBs. For symmetric link weights $w$, let $a^\star(w)$ be the largest edge weight in the minimum spanning trees of the targets, and let $b^\star(w)$ be the smallest weight between targets. The weights are strictly separated when $a^\star(w)<b^\star(w)$, and $m(w)=b^\star(w)-a^\star(w)$ is their separation margin, which \cref{sec:exp-recovery} measures on class-pure covers.

\begin{lemma}[Purity of the initial components]
\label{lem:initial-closure}
Under strict target separation, every component of $L_0$ lies inside one target if and only if every target contains at least two GBs.
\end{lemma}

\begin{IEEEproof}
Let $|T_k|\geq2$ and $i\in T_k$. A minimum spanning tree of $T_k$ has an edge at $i$ of weight at most $a^\star$, while every edge from $i$ to another target has weight at least $b^\star>a^\star$. The nearest neighbor of $i$ is therefore in $T_k$, so every initial link stays inside its target. Conversely, a one-ball target $\{i\}$ has no internal neighbor, so its nearest neighbor lies outside the target.
\end{IEEEproof}

A one-ball target is thus the only way for an initial link to cross targets, which is why \cref{thm:batch} assumes at least two GBs in every target.

\subsection{Recovery by Batch Merging}
\label{app:recovery}

We now prove \cref{thm:batch}, which characterizes exact recovery of $\mathcal T=\{T_1,\ldots,T_K\}$ by $\mathsf B(W,K)$ under strict separation when $2\leq K<M$ and every target contains at least two GBs.

\begin{IEEEproof}
Let $L_1$ be the partition after the first component round. A component that is a proper part of its target has an internal edge of weight at most $a^\star$, whereas a component equal to its target has only cross-target edges, all of weight at least $b^\star$. Once a cross-target merge is accepted and kept, later merging cannot reverse it. Since every target has at least two GBs, \cref{lem:initial-closure} makes $L_0$ pure, so $|L_0|\ge K$ and split-back stays inactive.

\emph{Necessity.} Suppose none of the three conditions holds. Then $|L_0|>K$, $|L_1|\geq K$, and some target is already one component of $L_0$. In the first component round, this target has no internal partner and must choose a component outside itself. The round does not fall below $K$, so it is kept together with this cross-target merge.

\emph{Sufficiency.} Three cases remain, one for each condition.
\begin{itemize}
  \item If $|L_0|=K$, then $L_0=\mathcal{T}$ and the algorithm stops.
  \item If $|L_1|<K$, reversing the round restores $L_0$. While more than $K$ components remain, some target is split and offers an internal merge of weight at most $a^\star<b^\star$. The merge with the smallest weight overall is therefore internal, and the partition stays pure until $L=\mathcal{T}$.
  \item Suppose every target holds at least two components of $L_0$. In the first round, every component is a proper part of its target, so each chooses a neighbor inside its target. In a later round with $|L|>K$, let $K_{\mathrm c}$ targets be complete and the other $K_{\mathrm f}=K-K_{\mathrm c}$ targets hold $n_{\mathrm f}\geq2K_{\mathrm f}$ components. The round keeps $|L|-K=n_{\mathrm f}-K_{\mathrm f}<n_{\mathrm f}$ directed links. The $n_{\mathrm f}$ rows of split targets have internal minimum values below $b^\star$, and the rows of complete targets have minimum values of at least $b^\star$. Every retained link is therefore internal. The partition stays pure until it reaches $K$ components, which gives $L=\mathcal{T}$.
\end{itemize}
\end{IEEEproof}

\section{Experimental Protocol}
\label{app:supporting-results}

Throughout this protocol, core scores are computed on the retained samples after batch merging and before refinement. Final scores cover all samples after refinement. Both leave out the ground-truth noise samples as in the main experiments.

\subsection{Datasets and Parameter Selection}
\label{supp:selected-configs}

In the tables, Synthetic-26 holds the 26 two-dimensional synthetic datasets, UCI-5 the five UCI development datasets, and Additional-10 the ten held-out real-world datasets. Synthetic-26 and UCI-5 form the 31-dataset development set, Development-31, and UCI-5 and Additional-10 form the 15 real-world datasets, Real-15. Synthetic-26 consists of the public GBCT benchmarks \cite{xia2024gbct} (\url{https://github.com/wylbdthxbw/GBC}) and P\_y, a five-cluster Gaussian dataset generated for this study. UCI-5 is drawn from the UCI Machine Learning Repository (\url{https://archive.ics.uci.edu/}). Additional-10 consists of Cell from the NGBC repository \cite{xie2024adaptive} (\url{https://github.com/xjnine/NGBC}) and nine datasets from OpenML (\url{https://www.openml.org/}) and scikit-learn. Among them, Soybean has categorical attributes, which are ordinally encoded with missing values as their own category. \Cref{tab:dataset-summary} lists the sample counts $N$, dimensions $d$, and ground-truth class counts $K$.

Parameters are selected on Development-31 alone, and Additional-10 never enters this selection. For methods given $K$, among the settings that return $K$ groups on all 31 datasets, we take the one with the highest mean ARI. Ties are broken by mean NMI, ACC, and macro-F1, and then by keeping the current value. For \DSGBC{}, a staged search changes one setting at a time while holding the others fixed. In order, it varies $q\in\{0.85,0.90,0.95\}$, the sparse-filter fraction in $\{0.1,0.2,0.3\}$, the small-group fraction in $\{0.05,0.1,0.2\}$, the split threshold above which a GB always splits in $\{10,20,40\}$, and $R\in\{3,5,8\}$. The search visits 11 distinct candidates and selects $q=0.85$, $R=8$, sparse-filter fraction $0.2$, small-group fraction $0.1$, and split threshold $20$, as listed in \cref{supp:tab:selected-configs}. The selected $q$ and $R$ lie at the ends of these coarse grids. The sensitivity analysis in \cref{sec:exp-sensitivity} samples 18 settings over the wider ranges $q\in[0.60,1.00]$ and $R\in[4,12]$, and there accuracy peaks near $q=0.85$ and stays flat across $R$.

The compared methods are tuned by the same rule on Development-31. GBCT searches minimum-ball sizes in $\{2,3,4,5\}$ and sparse-filter values in $\{0.1,0.2,0.3,0.4\}$. For $k$-means, we compare two initializations and three feature scalings (none, min-max, and z-score), each with 20 restarts and seed zero. DBSCAN-$K$ compares minimum-sample counts in $\{3,4,5,10\}$ under min-max or z-score scaling, and on each dataset it keeps the neighborhood radius whose cluster count is closest to $K$. \Cref{supp:tab:selected-configs} lists the selected values. The other methods run their official implementations with the fixed settings provided there. As in its official code, NGBC further standardizes the normalized features to zero mean and unit variance. No method is tuned again on Additional-10. On Segment, the spectral discretization of GBSC returns six clusters for $K=7$, and we score this partition as it is.

For SAGBC \cite{wang2026sagbc}, we evaluate the four settings recommended by its authors, with sampling ratio $\tau\in\{0.2,0.3\}$, affiliation count $\lambda\in\{4,5\}$, and radius multiplier $\gamma=2$. The setting $(\tau,\lambda,\gamma)=(0.2,4,2)$ gives the highest mean ARI on Development-31 at seed zero, and its inferred cluster count is not required to equal $K$. We run the published code (commit \texttt{66b6479}, \url{https://github.com/Du-Team/SAGBC}) on min-max normalized inputs, with its Spark operations executed one after another on a single machine. Two small checks are added. Splitting stops on a GB whose points are identical, and an isolated anchor forms its own single-point graph component, so that every point receives a label. We keep the split-size threshold of eight and the one-sided radius query of the published code. The pseudocode in \cite{wang2026sagbc} instead writes $\sqrt{t}$ for this threshold and uses the smaller of the two search radii. The main tables report the run with seed zero.

\begin{table}[!t]
\caption{Configurations selected on Development-31.}
\label{supp:tab:selected-configs}
\centering\scriptsize
\setlength{\tabcolsep}{3pt}
\begin{tabular}{@{}lll@{}}
\toprule
Method & Tuned parameters & Selected values \\
\midrule
\textbf{DS-GBC (ours)} & $q$, $R$, sparse-filter fraction & $0.85$, $8$, $0.2$ \\
 & small-group fraction, split threshold & $0.1$, $20$ \\
GBCT & minimum ball size, sparse-filter ratio & $2$, $0.2$ \\
$k$-means & initialization, feature scaling & $k$-means++, min-max \\
DBSCAN-$K$ & minimum samples, feature scaling & $10$, min-max \\
SAGBC & sampling $\tau$, affiliations $\lambda$, radius $\gamma$ & $0.2$, $4$, $2$ \\
\bottomrule
\end{tabular}

\end{table}

\subsection{Fixed-Cover Comparisons}
\label{app:extended-arms}
\label{app:matrix-construction}

In every fixed-cover comparison, only the relation changes. Each relation matrix receives the common shift of \cref{eq:shift}, and batch merging follows \cref{alg:batch} with split-back, so all relations return $K$ groups whenever $M\geq K$ and each collection mean covers all of its datasets.

The enclosing-ellipsoid gap $g_{\mathrm{ell}}$ removes from the center distance how far each GB's covariance ellipsoid reaches toward the other GB, after the ellipsoid is scaled to enclose all members. With centered members $Y_i$ and $\widehat\Sigma_i=Y_i^\top Y_i/n_i$, its regularized shape and enclosing scale are
\begin{align}
 \Sigma_i&=(1-\rho)\widehat\Sigma_i+\rho\,\frac{\operatorname{tr}\widehat\Sigma_i}{d}I,\\
 \kappa_i&=\max_{n\in I_i}\sqrt{(x_n-c_i)^\top\Sigma_i^{-1}(x_n-c_i)},
\end{align}
where the regularization weight $\rho$ is chosen from $\{10^{-3},10^{-2},10^{-1}\}$ by mean ARI on each collection, giving $\rho=10^{-1}$ in \cref{tab:relation-ablation}. The relation is then
\begin{multline}
 g_{\mathrm{ell}}(A_i,A_j)=\lVert c_i-c_j\rVert_2
 -\kappa_i\sqrt{u_{ij}^\top\Sigma_i u_{ij}}\\
 -\kappa_j\sqrt{u_{ji}^\top\Sigma_j u_{ji}}.
\end{multline}
Center distance uses $d_{ij}$ alone. The exact set distance is the smallest distance between a member of $A_i$ and a member of $A_j$, computed over every member pair.

The two boundary controls in \cref{sec:exp-controls} use the same covers as $g_q$. The radial quantile replaces each facing extent in \cref{eq:gap} by the $0.85$-quantile of the distances from the members to their center. Fixed shrinkage replaces it by $\alpha$ times the maximum projection, and mean final ARI on Development-31 selects $\alpha=0.7$ from $\{0.1,0.2,\ldots,1.0\}$, the value at which fixed shrinkage equals $g_q$ on two-member GBs.

In the cover and merger exchanges of \cref{sec:exp-dependence}, each cover keeps the same GBs under every merger. Single linkage removes the $K-1$ largest-weight edges of a minimum spanning tree of the same weights.

\subsection{Perturbation Settings}
\label{app:stress}

All three perturbation experiments in \cref{sec:exp-stress} use $q=0.85$, and the two that run the complete pipeline also use $R=8$. To vary the members per GB, we build covers by recursive 2-means with one initialization and a fixed seed, capping each GB at $n_{\max}\in\{4,8,16,32\}$ members. We skip covers with fewer than $2K$ GBs, which leaves 41, 41, 41, and 40 datasets, and we score the partitions after batch merging without refinement. On the 40 datasets shared by all four caps, the core ACC gain of $g_q$ over $g_1$ is $2.4$, $9.1$, $8.2$, and $11.8$ percentage points, and its gain over fixed shrinkage is $0.5$, $0.2$, $2.9$, and $3.9$ points.

The sparse-bridge experiment joins two clusters of 750 points each, either two blobs centered at $(0,0)$ and $(3,0)$ with standard deviation $0.5$ or two moons with radial noise $0.06$. A bridge of $b\in\{0,10,25,50,100\}$ points is then added between them. Its points are drawn uniformly at random along a segment and perturbed by Gaussian noise of standard deviation $0.03$. Between the blobs, the segment runs from $(0.9,0)$ to $(2.1,0)$. Between the moons, the points are divided between the segments from $(1,-0.08)$ to $(1,-0.42)$ and from $(0,0.58)$ to $(0,0.92)$. Bridge points count as noise and are left out of scoring, and each shape and bridge count uses ten random seeds. For irrelevant dimensions, we scale Synthetic-26 to $[0,1]^2$, embed it into $d\in\{2,8,32,128\}$ dimensions by a random matrix with orthonormal columns, and add Gaussian noise of standard deviation $0.02$ to every coordinate.

\section{Supporting Results}
\label{app:extended-results}

\subsection{Complete-Method Results}

\Cref{tab:full-baselines-inline} gives the mean scores of all methods in all four metrics. All 12 methods run on all 41 datasets. \Cref{fig:cd-dev31} ranks the ten methods given $K$ on Development-31, and \cref{tab:mean-ranks} ranks all twelve methods on Additional-10 and on all 41 datasets. Over all 41 datasets, \DSGBC{} has the lowest mean rank in both ACC and ARI, while on Additional-10 alone $k$-means has a slightly lower mean ACC rank.

\begin{table*}[!t]
\caption{Mean scores of all methods on Development-31 and Additional-10.}
\label{tab:full-baselines-inline}
\centering\scriptsize
\setlength{\tabcolsep}{5pt}
\renewcommand{\arraystretch}{0.95}
\begin{tabular}{@{}lcccccccc@{}}
\toprule
 & \multicolumn{4}{c}{Development-31} & \multicolumn{4}{c}{Additional-10} \\
\cmidrule(lr){2-5}\cmidrule(l){6-9}
Method & ACC & NMI & ARI & F1 & ACC & NMI & ARI & F1 \\
\midrule
\textbf{DS-GBC (ours)} & \textbf{0.9164} & \textbf{0.8999} & \textbf{0.8759} & \textbf{0.8881} & \underline{0.6649} & \underline{0.5856} & \underline{0.4554} & \underline{0.6199} \\
GBCT & \underline{0.8501} & \underline{0.8478} & \underline{0.8001} & \underline{0.8199} & 0.4631 & 0.3301 & 0.2232 & 0.3732 \\
AGB-MCC & 0.7946 & 0.7163 & 0.6925 & 0.7023 & 0.3671 & 0.1846 & 0.1052 & 0.2264 \\
GBSC & 0.7785 & 0.7625 & 0.6914 & 0.7598 & 0.5636 & 0.4508 & 0.3046 & 0.5151 \\
MDL-GBG & 0.6742 & 0.5945 & 0.4879 & 0.6084 & 0.6544 & 0.5614 & 0.4343 & 0.6004 \\
W-GBC & 0.6331 & 0.4702 & 0.4021 & 0.5730 & 0.4568 & 0.3286 & 0.2673 & 0.4080 \\
GE-DPC & 0.6837 & 0.6047 & 0.4926 & 0.6092 & 0.4771 & 0.3471 & 0.2161 & 0.3851 \\
HCDC & 0.8114 & 0.7756 & 0.7113 & 0.7539 & 0.6168 & 0.5342 & 0.3878 & 0.5419 \\
$k$-means & 0.6965 & 0.6089 & 0.5225 & 0.6746 & \textbf{0.6791} & \textbf{0.5941} & \textbf{0.5038} & \textbf{0.6809} \\
DBSCAN-$K$ & 0.7982 & 0.7419 & 0.6971 & 0.7592 & 0.4950 & 0.3681 & 0.2168 & 0.4321 \\
NGBC & 0.6999 & 0.6268 & 0.5659 & 0.6171 & 0.3890 & 0.2217 & 0.1332 & 0.2340 \\
SAGBC & 0.6470 & 0.5737 & 0.4968 & 0.5655 & 0.3543 & 0.1841 & 0.0942 & 0.2280 \\
\bottomrule
\end{tabular}

\end{table*}

\begin{table}[!t]
\caption{Mean ranks of all methods.}
\label{tab:mean-ranks}
\centering\footnotesize
\setlength{\tabcolsep}{3pt}
\begin{tabular}{lrrr}
\toprule
Method & Additional-10 ACC & All-41 ACC & All-41 ARI \\
\midrule
\DSGBC{} & \underline{3.65} & \textbf{2.77} & \textbf{2.68} \\
GBCT & 6.95 & \underline{4.74} & \underline{4.84} \\
HCDC & 4.90 & 5.18 & 5.43 \\
GBSC & 5.70 & 5.33 & 5.15 \\
$k$-means & \textbf{3.20} & 6.48 & 6.39 \\
DBSCAN-$K$ & 7.30 & 6.83 & 6.98 \\
MDL-GBG & 3.70 & 7.04 & 7.12 \\
AGB-MCC & 9.90 & 7.05 & 7.10 \\
GE-DPC & 6.50 & 7.44 & 7.41 \\
NGBC & 8.95 & 7.73 & 7.32 \\
W-GBC & 6.85 & 8.59 & 8.76 \\
SAGBC & 10.40 & 8.83 & 8.83 \\
\bottomrule
\end{tabular}

\end{table}

\Cref{tab:sagbc-stability} summarizes ten SAGBC runs (seeds zero through nine) at the selected configuration on all 41 datasets, averaging the within-dataset standard deviation over each collection. Since SAGBC infers the cluster count automatically, its seed-zero run returns a single cluster on nine datasets, including Isolet and Digits, yielding near-zero ARI on UCI-5.

\begin{table}[!t]
\caption{SAGBC results over ten seeds.}
\label{tab:sagbc-stability}
\centering\scriptsize
\setlength{\tabcolsep}{3pt}
\begin{tabular}{lrrrr}
\toprule
& \multicolumn{2}{c}{10-seed mean} & \multicolumn{2}{c}{Mean within-dataset SD} \\
\cmidrule(lr){2-3}\cmidrule(lr){4-5}
Collection & ACC & ARI & ACC & ARI \\
\midrule
Synthetic-26 & 0.7191 & 0.5766 & 0.1003 & 0.1637 \\
UCI-5 & 0.2885 & 0.0041 & 0.0034 & 0.0040 \\
Additional-10 & 0.3547 & 0.0950 & 0.0050 & 0.0036 \\
\bottomrule
\end{tabular}

\end{table}

\subsection{Effect of the Cover and the Merger}
\label{app:cover-dependence}

On the \DSGBC{} covers, $g_q$ keeps its gain under both the \DSGBC{} and GBCT mergers, as reported in \cref{tab:cover-merger}. Under $g_q$, the two round-based mergers produce identical core partitions on all 41 datasets, so their $g_q$ entries in \cref{tab:cover-merger} match. Under $g_1$, they differ only on WDBC and Wine, and these two datasets account for the gap between their $g_1$ baselines. Single linkage removes most of the gain, with core ACC $0.5985$ under $g_1$ and $0.6059$ under $g_q$ on all 41 covers. On the GBCT covers, Soybean retains only three GBs for $K=19$ and is excluded. Neither relation leads in core ACC on the remaining 40 covers, 14 of them real-world. Assigning GBCT's set-aside noise balls to their nearest clusters gives the same outcome, with final ACC $0.817$ under $g_1$ and $0.814$ under $g_q$ across those 40 datasets. This contrast follows the share of large GBs. Averaged over Real-15, the \DSGBC{} covers place $71.6\%$ of the retained samples in GBs with $n_i\geq8$, against $24.0\%$ for the GBCT covers. The same average over Synthetic-26 is $17.2\%$ for the \DSGBC{} covers.

\begin{table}[!t]
\caption{Core ACC under exchanged covers and mergers; $n$ counts covers with $M\geq K$.}
\label{tab:cover-merger}
\centering\scriptsize
\setlength{\tabcolsep}{4pt}
\renewcommand{\arraystretch}{0.94}
\begin{tabular}{llrrr}
\toprule
Cover & Merger & $n$ & $g_1$ & $g_q$ \\
\midrule
\multicolumn{5}{l}{\emph{All datasets}} \\
\DSGBC{} & \DSGBC{} & 41 & 0.7728 & 0.8253 \\
\DSGBC{} & GBCT & 41 & 0.7626 & 0.8253 \\
GBCT & \DSGBC{} & 40 & 0.8237 & 0.8230 \\
GBCT & GBCT & 40 & 0.8211 & 0.8170 \\
\midrule
\multicolumn{5}{l}{\emph{Real-world datasets}} \\
\DSGBC{} & \DSGBC{} & 15 & 0.4940 & 0.6027 \\
\DSGBC{} & GBCT & 15 & 0.4661 & 0.6027 \\
GBCT & \DSGBC{} & 14 & 0.5938 & 0.5866 \\
GBCT & GBCT & 14 & 0.5722 & 0.5592 \\
\bottomrule
\end{tabular}

\end{table}

\subsection{Running Time and Reproducibility}
\label{app:per-dataset}

\begin{table}[!t]
\caption{Single-thread wall-clock time in seconds.}
\label{tab:runtime}
\centering\scriptsize
\setlength{\tabcolsep}{5pt}
\renewcommand{\arraystretch}{0.94}
\begin{tabular}{lrrr}
\toprule
Method & Synthetic-26 & Real-7 & All 33 \\
\midrule
$k$-means & \textbf{0.4} & \textbf{4.0} & \textbf{4.5} \\
AGB-MCC & 28.9 & \underline{40.2} & \underline{69.1} \\
\textbf{DS-GBC (ours)} & 27.7 & 68.9 & 96.7 \\
GBCT & 17.7 & 208.7 & 226.3 \\
HCDC & 162.0 & 144.8 & 306.8 \\
GBSC & \underline{8.8} & 1006.1 & 1014.8 \\
\bottomrule
\end{tabular}

\end{table}

\Cref{tab:runtime} lists the single-thread running times of six methods on the 33 datasets of Synthetic-26 and Real-7, which adds Cell and Soybean to UCI-5. All of these runs were timed in one session under the same environment, so their totals are directly comparable. The other methods and the remaining eight real-world datasets were run separately and are not timed here. Two methods, $k$-means and AGB-MCC, run faster than \DSGBC{}, and GBCT, HCDC, and GBSC run slower. The slowest \DSGBC{} run takes $53.1$\,s on HAR Smartphones, with $10\,299$ samples, 561 features, and a cover of $1\,062$ GBs. All runs use fixed seeds.

\end{document}